\pdfoutput=1
\documentclass[11pt,letterpaper]{article}
\usepackage{newtxtext}
\usepackage[T1]{fontenc}
\usepackage[hmargin=1.25in,vmargin=1in]{geometry}
\usepackage{amsmath,amssymb,booktabs,graphicx,microtype,placeins,float}
\usepackage{algorithm,algpseudocode}
\usepackage{enumitem}
\usepackage[authoryear,square,comma]{natbib}
\bibpunct{[}{]}{,}{a}{,}{,}
\usepackage{xcolor}
\usepackage{fontawesome5}
\usepackage[colorlinks=true,allcolors=blue,hypertexnames=false]{hyperref}
\hypersetup{pdftitle={Toner: Improving Muon and AdamW with Input Geometry},pdfauthor={Mohamad Amin Mohamadi, Kaiyue Wen, Tianhao Wang, Zhiyuan Li}}
\DeclareMathOperator{\polar}{polar}
\DeclareMathOperator{\tr}{tr}
\newcommand{\E}{\mathbb{E}}
\floatstyle{plain}
\newfloat{algbox}{tbp}{loa}
\newcommand{\paperfigwidth}{\textwidth}
\AddToHook{env/table/begin}{%
  \renewcommand{\arraystretch}{1.12}\setlength{\tabcolsep}{6.5pt}%
  \addtolength{\abovecaptionskip}{3pt}}
\title{\textbf{Toner: Improving Muon and AdamW with Input Geometry}}
\author{Mohamad Amin Mohamadi$^{\dagger}$ \quad Kaiyue Wen$^{\ddagger}$ \quad
        Tianhao Wang$^{\S}$ \quad Zhiyuan Li$^{\dagger}$\\[1pt]
        {\footnotesize\href{https://github.com/mohamad-amin/Toner}{\faGithub\hspace{.35em}Code and training configurations}\qquad
         \href{https://mohamad-amin.github.io/blog/toner/}{\faGlobe\hspace{.35em}Research blog}}}
\date{}
\begin{document}
\maketitle
\vspace{-1em}
\begingroup
\renewcommand{\thefootnote}{\fnsymbol{footnote}}
\footnotetext[2]{Toyota Technological Institute at Chicago. \quad
  $^{\ddagger}$Stanford University. \quad $^{\S}$University of California San Diego.}
\endgroup
\begin{abstract}
In transformers, layer inputs are strongly anisotropic: they have much larger components along a few directions than along the rest. Yet standard pretraining optimizers such as Muon and AdamW do not explicitly account for this input geometry. We introduce Toner, a lightweight preconditioning rule that uses each layer's running input second moment to construct updates in transformed coordinates where layer inputs are better conditioned and map them back to the original weights. Applied to Muon (MuonT), this places inverse powers of the input second moment before and after orthogonalization, paired with weight decay shaped by the outer factor. Although the coordinate derivation uses equal exponents on both sides, the inner and outer factors play distinct roles: the inner factor primarily reorients the update, while the outer factor rescales output changes along each input direction. Decoupling the two exponents to use stronger inner than outer preconditioning works markedly better in practice. The same preconditioning rule extends to AdamW (AdamT) with equal exponents. Across Marin and modded-nanoGPT pretraining, MuonT (up to 1.2B parameters) and AdamT (up to 520M) match or improve on their base optimizers, with larger gains at larger batch sizes. At 1.2B, MuonT saves an estimated 13.0\% of tokens at a 4M-token batch while adding under 2\% to training time, and 22.5\% at an 8M-token batch; at 130M, it beats Muon using one-third fewer updates at the same token budget.
\end{abstract}
\begingroup
\setlength{\abovecaptionskip}{5pt}
\suppressfloats[t]
\begin{figure}[t]
\centering\includegraphics[width=\paperfigwidth]{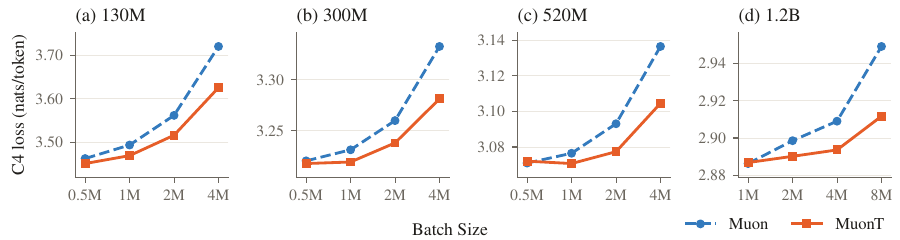}
\caption{\textbf{MuonT improves on Muon across model sizes, especially at larger batch sizes.} Final C4 validation loss versus batch size for four Marin models trained at roughly 20 tokens per non-embedding parameter (2.68B--24.16B tokens).}
\label{fig:overview}
\end{figure}
\endgroup

\setlength{\parskip}{3pt plus 0.5pt minus 0.25pt}
\section{Introduction}

Recent pretraining benchmarks \citep{liu2025,wen2025,khona2026} show that matrix-based optimizers such as Muon \citep{jordan2024} and SOAP \citep{vyas2024} reach target validation losses in fewer tokens than AdamW \citep{adamw2019}. Like Shampoo \citep{gupta2018}, they exploit the matrix structure of hidden weights, and Muon variants have been adopted in frontier models including Kimi K2, Kimi K3, and DeepSeek-V4 \citep{kimi2025,kimi2026,deepseek2026}.

A key motivation for Muon, and for spectral gradient descent more broadly \citep{carlson2015ssd,carlson2015,bernstein2024}, is to keep the change in each layer's output well controlled after each optimization step. Specifically, for a linear layer $\mathbf{y}=\mathbf{W}\mathbf{x}$, choosing $\Delta \mathbf{W}$ by steepest descent under the spectral norm bounds the output change $\Delta \mathbf{y}=\Delta \mathbf{W} \mathbf{x}$ for every unit-norm input and produces an orthogonalized update. Because the spectral norm is data-independent, it does not account for the distribution of $\mathbf{x}$. As \citet{du2026} observe, however, transformer layer inputs are strongly anisotropic, with much larger components along some directions than others. We see the same anisotropy across the 32 attention layers of a Muon-trained Marin 130M model, where a single leading direction out of 512 accounts for a median of 21\% of the average squared input norm (Figure~\ref{fig:geometry}a). Under an exact orthogonal update on these layers, the input component along this leading direction alone contributes 21\% of the average squared output change. Because an orthogonal update moves weights by the same amount along every input direction, a single learning rate cannot keep output changes from these dominant directions controlled without slowing learning along the remaining directions.

To address this input anisotropy, a direct approach is to incorporate each layer's input statistics into the optimizer. Activation statistics have long been used to improve conditioning during training \citep{lecun1998,martens2015,desjardins2015}, and recent work has begun combining them with Muon and AdamW. Some Muon variants use input statistics only before orthogonalization \citep{du2026,zhang2026dopr} and thus cannot directly rescale the orthogonalized update along individual input directions. Others apply the same input factor before and after orthogonalization \citep{marinpr,che2026}, so the two operations cannot be tuned independently. GO-MUON \citep{che2026} also incurs the cost of estimating output-gradient statistics. More broadly, it remains unclear how these design choices affect large-scale language-model pretraining. This raises a natural question: how should layer input statistics be used to build a lightweight preconditioning rule that improves both Muon and AdamW at scale?

We introduce \textbf{Toner}, a lightweight preconditioning framework that adapts base optimizers such as Muon and AdamW to each layer's running input second moment $\mathbf{C}=\E[\mathbf{x}\mathbf{x}^\top]$. As a starting point, consider reparameterizing a linear layer as $\mathbf{y}=\mathbf{W}\mathbf{x}=\widetilde{\mathbf{W}}(\mathbf{R}\mathbf{x})$ with $\mathbf{W}=\widetilde{\mathbf{W}} \mathbf{R}$ and $\mathbf{R}\propto \mathbf{C}^{-\alpha}$ for some exponent $\alpha>0$, so that the rescaled input $\mathbf{R}\mathbf{x}$ has a better-conditioned second moment without changing the layer output. Running a base optimizer on $\widetilde{\mathbf{W}}$ and converting its step $\Delta\widetilde{\mathbf{W}}$ back via $\Delta \mathbf{W}=\Delta\widetilde{\mathbf{W}} \mathbf{R}$ yields an update directly on the original weights $\mathbf{W}$, with no change to the forward pass. For Muon, this reparameterization corresponds to steepest descent under a $\mathbf{C}$-weighted spectral norm, which penalizes weight updates more heavily along dominant input directions. In particular, given the momentum matrix $\mathbf{M}$, this produces the update direction $\polar(\mathbf{M}\mathbf{R})\mathbf{R}$ (omitting damping and normalization), where the same factor $\mathbf{R}$ appears both before and after orthogonalization by the polar factor. To align weight decay with the rescaling induced by the outer factor $\mathbf{R}$, we take a separate gradient step on the original weight penalty in the transformed coordinates. This yields \textbf{shaped weight decay}.

Although this reparameterization places the same factor on both sides of $\polar(\mathbf{M}\mathbf{R})\mathbf{R}$, the two factors play distinct roles. Intuitively, the inner factor before orthogonalization reorients the output change induced by each input eigendirection, whereas the outer factor after orthogonalization rescales its magnitude. Allowing the inner and outer exponents $a,b\geq 0$ to differ yields \textbf{MuonT}, whose update direction corresponds to
\[
\mathbf{D}_{a,b}=\polar(\mathbf{M}\mathbf{C}^{-a})\,\mathbf{C}^{-b}
\]
(again omitting damping and normalization), paired with shaped weight decay tied to the outer factor $\mathbf{C}^{-b}$. Empirically, we observe that decoupling the two exponents to use stronger inner preconditioning with milder outer scaling improves over equal exponents such as $(1/4,1/4)$ and $(1/2,1/2)$; we adopt $(a,b)=(1/2,1/8)$ as our default configuration. Beyond Muon, applying the same preconditioning framework to AdamW yields \textbf{AdamT}, and both variants match or outperform their base optimizers in language-model pretraining.

Our main contributions are as follows:
\begin{itemize}
\item We develop Toner, a lightweight preconditioning framework that addresses input anisotropy by using each layer's running input second moment to transform optimizer updates and apply shaped weight decay. Toner plugs readily into different base optimizers. Specifically, instantiating it on Muon and AdamW yields MuonT and AdamT, which match or improve over the original Muon and AdamW optimizers (Section~\ref{sec:method}).
\item Across Marin \citep{marin} (up to 1.2B non-embedding parameters for MuonT and 520M for AdamT) and modded-nanoGPT \citep{jordan2024modded}, MuonT and AdamT achieve larger validation-loss improvements over Muon and AdamW as batch size grows. In particular, on the 1.2B Marin model, MuonT saves an estimated 13.0\% of tokens with a batch size of 4M tokens (adding under 2\% to training time) and 22.5\% with a batch size of 8M tokens (Section~\ref{sec:experiments}; Figure~\ref{fig:overview}).
\item We analyze the distinct roles of MuonT's inner and outer preconditioning factors (applied before and after orthogonalization) and their exponents. Through exponent sweeps, learning-rate sweeps, and ablations on weight decay, we show that decoupling the two exponents improves over equal-exponent variants and that shaped weight decay makes outer scaling more effective at all four tested batch sizes (Sections~\ref{sec:method} and~\ref{sec:analysis}).
\end{itemize}

\section{Preliminaries and Motivation}\label{sec:background}

\paragraph{Notation.}
We write $\|\cdot\|_2$ for the Euclidean norm on vectors, $\langle \mathbf{A},\mathbf{B}\rangle=\tr(\mathbf{A}^\top \mathbf{B})$ and $\|\cdot\|_F$ for the Frobenius inner product and norm on matrices, and $\|\mathbf{A}\|_{\mathrm{op}}=\sup_{\|\mathbf{x}\|_2=1}\|\mathbf{A}\mathbf{x}\|_2$ for the spectral norm. For a matrix $\mathbf{A}$ with singular value decomposition $\mathbf{A}=\mathbf{U}\boldsymbol{\Sigma} \mathbf{V}^\top$ retaining only its nonzero singular values, we define its polar factor as $\polar(\mathbf{A})=\mathbf{U}\mathbf{V}^\top$.

\subsection{Muon and AdamW}\label{sec:baselines}

In the following discussion, we consider a linear layer $\mathbf{y}=\mathbf{W}\mathbf{x}$ with weight matrix $\mathbf{W}\in\mathbb{R}^{d_{\mathrm{out}}\times d_{\mathrm{in}}}$ and input $\mathbf{x}\in\mathbb{R}^{d_{\mathrm{in}}}$. At step $t$, let $\mathbf{G}_t$ denote the stochastic gradient of the loss with respect to $\mathbf{W}_t$.

\paragraph{Muon.}
Let $\mathbf{M}_t$ be the momentum matrix accumulating past gradients (for instance, via heavy-ball or Nesterov momentum). We use the matrix-shape scaling of \citet{jordan2024} together with decoupled weight decay as in \citet{liu2025}. Muon then updates $\mathbf{W}_t$ by
\[
\mathbf{W}_{t+1}=(1-\eta_t\lambda)\mathbf{W}_t
-\eta_t s\,\polar(\mathbf{M}_t),
\]
where $\eta_t$ is the learning rate, $\lambda$ is the weight decay coefficient, and $s=\sqrt{\max(1,d_{\mathrm{out}}/d_{\mathrm{in}})}$ is a shape-dependent scale factor. In practice, $\polar(\mathbf{M}_t)$ is approximated with Newton--Schulz iterations $\mathrm{NS}(\mathbf{M}_t)$ \citep{higham2008,amsel2026}. We work directly with $\polar(\cdot)$ throughout our analysis and defer this approximation to the practical algorithms in Section~\ref{sec:implementation}.

Muon corresponds to spectral steepest descent with momentum \citep{carlson2015ssd,carlson2015,bernstein2024,pethick2025}. Specifically, by spectral--nuclear norm duality,
\begin{equation}
\polar(\mathbf{M})\in
\operatorname*{arg\,max}_{\|\mathbf{D}\|_{\mathrm{op}}\leq1}
\langle \mathbf{M},\mathbf{D}\rangle.
\label{eq:spectral-duality}
\end{equation}
When $\mathbf{M}$ has full column rank, $\polar(\mathbf{M})^\top\polar(\mathbf{M})=\mathbf{I}_{d_{\mathrm{in}}}$, so the polar factor is an isometry.

\paragraph{AdamW.}
AdamW \citep{adamw2019} extends Adam \citep{adam2015} with decoupled weight decay and adapts each coordinate independently using exponential moving averages $\mathbf{m}_t=\beta_1 \mathbf{m}_{t-1}+(1-\beta_1)\mathbf{G}_t$ and $\mathbf{v}_t=\beta_2 \mathbf{v}_{t-1}+(1-\beta_2)\mathbf{G}_t^{\odot 2}$ with decay rates $\beta_1,\beta_2\in[0,1)$, where $\mathbf{G}_t^{\odot 2}$ denotes the elementwise square. Its update is
\[
\mathbf{W}_{t+1}=(1-\eta_t\lambda)\mathbf{W}_t
-\eta_t\frac{\widehat{\mathbf{m}}_t}{\sqrt{\widehat{\mathbf{v}}_t}+\epsilon_{\mathrm{Adam}}},
\]
where $\widehat{\mathbf{m}}_t=\mathbf{m}_t/(1-\beta_1^t)$ and $\widehat{\mathbf{v}}_t=\mathbf{v}_t/(1-\beta_2^t)$ are the bias-corrected moments, $\epsilon_{\mathrm{Adam}}>0$ is a small stability constant, and the division and square root are performed elementwise. Because these updates are applied coordinatewise, AdamW's performance depends strongly on the coordinate basis of the parameter space \citep{xie2025linf}.

\subsection{Input Anisotropy and Output Changes}\label{sec:geometry}

\begin{figure}[t]
\centering\includegraphics[width=\paperfigwidth]{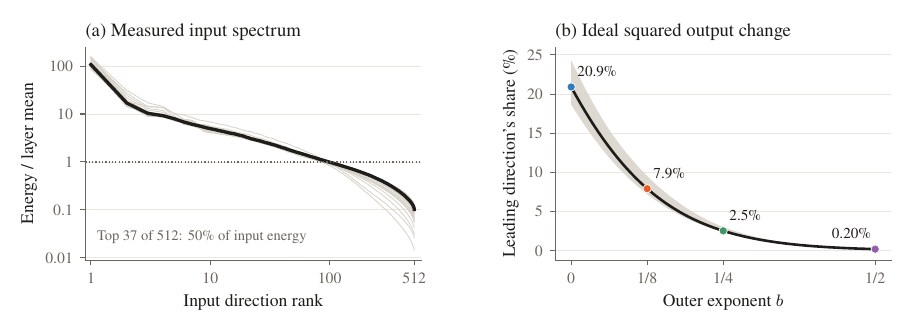}
\caption{\textbf{Input anisotropy and the effect of outer scaling on output changes in Marin 130M.} (a) Input second-moment spectra across the 32 attention layers after 2.68B tokens of Muon training (estimated on 16 held-out 4,096-token C4 sequences from Paloma; \citealp{paloma}); thin curves show individual layers and the bold curve their median. (b) Fraction of $\E[\|\Delta \mathbf{W} \mathbf{x}\|_2^2]$ contributed by the leading input direction when $\|\Delta \mathbf{W} \mathbf{q}_i\|_2 \propto c_i^{-b}$ (median and interquartile range across the same layers; Eq.~\eqref{eq:feature-allocation}, Section~\ref{sec:split}, omitting damping and weight decay).}
\label{fig:geometry}
\end{figure}

At the current model weights, let $\mathbf{x}\in\mathbb{R}^{d_{\mathrm{in}}}$ denote a random layer input induced by the data distribution (across sequences and token positions), and let $\mathbf{C}=\E[\mathbf{x}\mathbf{x}^\top]$ be its second moment, with the expectation taken over $\mathbf{x}$. Let $\mathbf{C}=\mathbf{Q}\operatorname{diag}(c_1,\ldots,c_{d_{\mathrm{in}}})\mathbf{Q}^\top$ be its eigendecomposition with eigenvalues $c_1\geq\cdots\geq c_{d_{\mathrm{in}}}\geq 0$, so that the columns $\mathbf{q}_i$ of $\mathbf{Q}$ are orthonormal input directions and each $c_i=\E[(\mathbf{q}_i^\top \mathbf{x})^2]$ is the second moment of $\mathbf{x}$ along $\mathbf{q}_i$. For a fixed weight update $\Delta \mathbf{W}$, the resulting output change $\Delta \mathbf{y}=\Delta \mathbf{W} \mathbf{x}$ has expected squared norm
\begin{equation}
\E\bigl[\|\Delta \mathbf{W}\mathbf{x}\|_2^2\bigr]
=\tr(\Delta \mathbf{W}\mathbf{C}\Delta \mathbf{W}^\top)
=\sum_{i=1}^{d_{\mathrm{in}}} c_i\|\Delta \mathbf{W} \mathbf{q}_i\|_2^2.
\label{eq:feature-energy}
\end{equation}
Each input direction $\mathbf{q}_i$ contributes according to its second moment $c_i$ and the squared norm $\|\Delta \mathbf{W} \mathbf{q}_i\|_2^2$. Here, we consider the polar update direction $\Delta \mathbf{W}=\polar(\mathbf{M})$ alone, excluding weight decay and scalar learning-rate scaling. When $\mathbf{M}$ has full column rank, $\polar(\mathbf{M})$ is an isometry (Section~\ref{sec:baselines}), so $\|\Delta \mathbf{W} \mathbf{q}_i\|_2=1$ for every $i$ and direction $\mathbf{q}_i$ accounts for a fraction $c_i/\tr(\mathbf{C})$ of $\E[\|\Delta \mathbf{W} \mathbf{x}\|_2^2]$.

In transformer layers, however, this spectrum is highly skewed (Figure~\ref{fig:geometry}a). Across the 32 attention layers of a Muon-trained Marin 130M model, the leading eigenvalue $c_1$ is 85--156 times the layer mean $\tr(\mathbf{C})/d_{\mathrm{in}}$, roughly 80\% of eigenvalues lie below this mean, and on the median curve 37 of the 512 directions account for half of $\tr(\mathbf{C})=\E[\|\mathbf{x}\|_2^2]$ (with the leading direction alone at 21\%). This matches earlier observations of activation concentration in transformers \citep{ethayarajh2019,dettmers2022,sun2024}. Under a full-column-rank polar update, Eq.~\eqref{eq:feature-energy} carries this entire spectral skew directly into the per-direction contributions $c_i\|\Delta \mathbf{W} \mathbf{q}_i\|_2^2$. \citet{davis2025spectral} show that intermediate activations often have low stable rank and study how this can favor spectral over Euclidean updates. The leading direction's share $c_1/\tr(\mathbf{C})$ is precisely the reciprocal of the stable rank $\|\mathbf{X}\|_F^2/\|\mathbf{X}\|_{\mathrm{op}}^2$ of the matrix $\mathbf{X}$ whose rows are the sampled inputs. In Section~\ref{sec:method}, we address this imbalance by incorporating $\mathbf{C}$ into the optimizer so that updates adapt to the input geometry rather than treating all input directions uniformly.

\section{The Toner Method: Preconditioning with Input Geometry}\label{sec:method}

To address the input anisotropy observed in Section~\ref{sec:geometry}, this section presents Toner, which incorporates each layer's input second moment $\mathbf{C}$ into a base optimizer. Section~\ref{sec:coordinates} constructs this transformation through a linear change of parameter coordinates and derives the resulting shaped weight decay. Section~\ref{sec:split} instantiates the framework on Muon and decouples the inner and outer exponents to define MuonT. Section~\ref{sec:implementation} presents the practical implementation of MuonT, justifies its default exponents, and summarizes the extension to AdamW (AdamT).

\subsection{Transformed Coordinates and Shaped Weight Decay}\label{sec:coordinates}

To make a base optimizer account for the skewed input spectrum of Section~\ref{sec:geometry}, we run it under a linear change of parameter coordinates. Given an objective $L(\boldsymbol{\theta})$ and a fixed invertible linear map $\boldsymbol{\theta}=\mathcal{R}(\widetilde{\boldsymbol{\theta}})$, we apply the base optimizer to the transformed objective $\widetilde{L}(\widetilde{\boldsymbol{\theta}})=L(\mathcal{R}(\widetilde{\boldsymbol{\theta}}))$ from $\widetilde{\boldsymbol{\theta}}_0=\mathcal{R}^{-1}(\boldsymbol{\theta}_0)$ and map its iterates back via $\boldsymbol{\theta}_t=\mathcal{R}(\widetilde{\boldsymbol{\theta}}_t)$. Whenever the base optimizer is not invariant to $\mathcal{R}$, mapping the iterates back defines a different update rule on $\boldsymbol{\theta}$ and can substantially change the optimization dynamics.

We follow the setting of Section~\ref{sec:background} and consider a linear layer $\mathbf{y}=\mathbf{W}\mathbf{x}$ with weight matrix $\mathbf{W}\in\mathbb{R}^{d_{\mathrm{out}}\times d_{\mathrm{in}}}$, where the distribution of the input $\mathbf{x}\in\mathbb{R}^{d_{\mathrm{in}}}$ has second moment $\mathbf{C}=\E[\mathbf{x}\mathbf{x}^\top]$. We set $\mathcal{R}(\widetilde{\mathbf{W}})=\widetilde{\mathbf{W}} \mathbf{R}$ for a symmetric positive-definite matrix $\mathbf{R}\in\mathbb{R}^{d_{\mathrm{in}}\times d_{\mathrm{in}}}$. Because $\mathbf{W}\mathbf{x}=\widetilde{\mathbf{W}}(\mathbf{R}\mathbf{x})$, this reparameterization transforms the layer input to $\mathbf{R}\mathbf{x}$ without changing the forward computation. The transformed inputs $\mathbf{R}\mathbf{x}$ have second moment $\E[(\mathbf{R}\mathbf{x})(\mathbf{R}\mathbf{x})^\top]=\mathbf{R}\mathbf{C}\mathbf{R}$. When $\mathbf{C}$ is positive definite, taking $\mathbf{R}=\mathbf{C}^{-1/2}$ whitens this second moment to the identity matrix $\mathbf{I}_{d_{\mathrm{in}}}$, whereas $\mathbf{R}\propto \mathbf{C}^{-\alpha}$ with $0<\alpha<1/2$ partially flattens its spectrum. For a fixed $\mathbf{R}$, the base optimizer receives the transformed gradient $\widetilde{\mathbf{G}}=\nabla_{\widetilde{\mathbf{W}}}\widetilde L=\mathbf{G}\mathbf{R}$, and its update $\Delta\widetilde{\mathbf{W}}$ maps back to $\Delta \mathbf{W}=\Delta\widetilde{\mathbf{W}} \mathbf{R}$.

\paragraph{Shaped weight decay.}
Applying standard decoupled weight decay directly to $\widetilde{\mathbf{W}}$ ($\Delta\widetilde{\mathbf{W}}_{\mathrm{decay}}=-\eta\lambda\widetilde{\mathbf{W}}$) maps back to $\Delta \mathbf{W}_{\mathrm{decay}}=-\eta\lambda\widetilde{\mathbf{W}} \mathbf{R}=-\eta\lambda \mathbf{W}$. This decay remains uniform across all input directions even though $\Delta \mathbf{W}=\Delta\widetilde{\mathbf{W}} \mathbf{R}$ rescales the main update. To incorporate the coordinate change into the decay term while keeping it decoupled from the main update, note that uniform decay $-\eta\lambda \mathbf{W}$ coincides with a gradient step on $\frac{\lambda}{2}\|\mathbf{W}\|_F^2$. Expressing this penalty in transformed coordinates as $\frac{\lambda}{2}\|\widetilde{\mathbf{W}} \mathbf{R}\|_F^2$ gives gradient $\lambda\widetilde{\mathbf{W}} \mathbf{R}^2=\lambda \mathbf{W}\mathbf{R}$ with respect to $\widetilde{\mathbf{W}}$. Taking the separate step $\Delta\widetilde{\mathbf{W}}_{\mathrm{decay}}=-\eta\lambda \mathbf{W}\mathbf{R}$ and mapping it back via $\Delta \mathbf{W}_{\mathrm{decay}}=\Delta\widetilde{\mathbf{W}}_{\mathrm{decay}}\mathbf{R}$ yields the shaped weight decay update
\begin{equation}
\Delta \mathbf{W}_{\mathrm{decay}}=-\eta\lambda \mathbf{W}\mathbf{R}^2.
\label{eq:shaped-decay}
\end{equation}
When $\mathbf{R}\propto \mathbf{C}^{-\alpha}$ with $\alpha>0$, each input eigendirection $\mathbf{q}_i$ satisfies $\mathbf{R}^2 \mathbf{q}_i\propto c_i^{-2\alpha}\mathbf{q}_i$, so the effective decay coefficient is smaller along large-eigenvalue directions and larger along small-eigenvalue directions.

\subsection{Decoupling Inner and Outer Exponents in Muon}\label{sec:split}

\paragraph{Muon in transformed coordinates.}
We now instantiate the coordinate transformation of Section~\ref{sec:coordinates} on Muon. With $\mathbf{R}$ fixed, momentum is a linear combination of past gradients, so the transformed momentum is $\widetilde{\mathbf{M}}=\mathbf{M}\mathbf{R}$. Applying Muon's polar update in transformed coordinates and mapping back via $\Delta \mathbf{W}=\Delta\widetilde{\mathbf{W}} \mathbf{R}$ yields the update direction
\[
\mathbf{D}=\polar(\mathbf{M}\mathbf{R})\mathbf{R}.
\]
This direction maximizes $\langle \mathbf{M},\mathbf{D}\rangle$ subject to $\|\mathbf{D}\mathbf{R}^{-1}\|_{\mathrm{op}}\leq 1$. This follows from the GO-MUON analysis of \citet[Theorem~1]{che2026} by setting the left factor to $\mathbf{I}$ and the right factor to $\mathbf{R}$ (Section~\ref{sec:related}).

Muon's constraint $\|\mathbf{D}\|_{\mathrm{op}}\leq 1$ in Eq.~\eqref{eq:spectral-duality} bounds the worst-case output change over unit-norm inputs. When $\mathbf{C}$ is positive definite and $\mathbf{R}=\mathbf{C}^{-1/2}$, the weighted constraint $\|\mathbf{D}\mathbf{C}^{1/2}\|_{\mathrm{op}}\leq 1$ bounds the root-mean-square output change along every unit output direction $\mathbf{u}$, since $\E[(\mathbf{u}^\top \mathbf{D}\mathbf{x})^2]=\|\mathbf{C}^{1/2}\mathbf{D}^\top \mathbf{u}\|_2^2$. Because $\mathbf{C}^{1/2}$ weights each input eigendirection $\mathbf{q}_i$ by $\sqrt{c_i}$, this constraint penalizes updates more heavily along large-eigenvalue input directions.

\paragraph{Decoupling inner and outer exponents.}
In the update $\mathbf{D}=\polar(\mathbf{M}\mathbf{R})\mathbf{R}$, the coordinate change of Section~\ref{sec:coordinates} places the same factor $\mathbf{R}$ before and after orthogonalization and thus ties together two distinct operations. The inner factor transforms the momentum before orthogonalization, whereas the outer factor rescales the resulting update along each input eigendirection. Assuming $\mathbf{C}$ is positive definite, we decouple their exponents and define
\[
\mathbf{D}_{a,b}=\polar(\mathbf{M}\mathbf{R}_a)\mathbf{R}_b,
\qquad \mathbf{R}_\alpha\propto \mathbf{C}^{-\alpha},
\]
where $a,b\geq 0$ are the inner and outer exponents.

Suppose $\mathbf{M}\in\mathbb{R}^{d_{\mathrm{out}}\times d_{\mathrm{in}}}$ has full column rank, so that $\mathbf{O}_a=\polar(\mathbf{M}\mathbf{R}_a)$ has orthonormal columns ($\mathbf{O}_a^\top \mathbf{O}_a=\mathbf{I}_{d_{\mathrm{in}}}$). Write $\mathbf{R}_\alpha \mathbf{q}_i=r_{\alpha,i}\mathbf{q}_i$ with $r_{\alpha,i}\propto c_i^{-\alpha}$ for each eigenvector $\mathbf{q}_i$ of $\mathbf{C}$. By Eq.~\eqref{eq:spectral-duality}, $\mathbf{O}_a$ maximizes $\langle \mathbf{M}\mathbf{R}_a,\mathbf{O}\rangle=\sum_{i=1}^{d_{\mathrm{in}}} r_{a,i}\langle \mathbf{M}\mathbf{q}_i,\mathbf{O}\mathbf{q}_i\rangle$ over matrices with orthonormal columns. Increasing $a$ therefore places more relative weight on aligning $\mathbf{O}_a \mathbf{q}_i$ with $\mathbf{M} \mathbf{q}_i$ along small-eigenvalue directions, while preserving $\|\mathbf{O}_a \mathbf{q}_i\|_2=1$ for every $i$. By contrast, the outer factor sets the update magnitude along each input eigendirection directly, since $\mathbf{D}_{a,b}\mathbf{q}_i=r_{b,i}\mathbf{O}_a \mathbf{q}_i$ gives $\|\mathbf{D}_{a,b}\mathbf{q}_i\|_2=r_{b,i}$. By Eq.~\eqref{eq:feature-energy}, direction $\mathbf{q}_i$ accounts for the following fraction of the expected squared output change
\begin{equation}
\frac{c_i\|\mathbf{D}_{a,b}\mathbf{q}_i\|_2^2}{\E\bigl[\|\mathbf{D}_{a,b}\mathbf{x}\|_2^2\bigr]}
=\frac{c_i r_{b,i}^{\,2}}{\sum_{j=1}^{d_{\mathrm{in}}} c_j r_{b,j}^{\,2}}
=\frac{c_i^{1-2b}}{\sum_{j=1}^{d_{\mathrm{in}}} c_j^{1-2b}}.
\label{eq:feature-allocation}
\end{equation}
Only $b$ appears in this expression. Setting $b=0$ recovers Muon's fraction $c_i/\tr(\mathbf{C})$, whereas $b=1/2$ equalizes the contributions across all input eigendirections. Evaluated on the Marin 130M input spectra, Eq.~\eqref{eq:feature-allocation} lowers the leading direction's median fraction from 21\% at $b=0$ to 7.9\% at $b=1/8$ (Figure~\ref{fig:geometry}b). For wide matrices ($d_{\mathrm{out}}<d_{\mathrm{in}}$), $\mathbf{M}$ cannot have full column rank, so $a$ can also affect $\|\mathbf{D}_{a,b}\mathbf{q}_i\|_2$ (Appendix~\ref{app:geometry}).

\paragraph{The MuonT update.}
When the inner and outer exponents differ, we set $\mathbf{R}=\mathbf{R}_b$ in the shaped weight decay update of Eq.~\eqref{eq:shaped-decay}, because $\mathbf{R}_b$ controls the update magnitudes $\|\mathbf{D}_{a,b}\mathbf{q}_i\|_2$ in Eq.~\eqref{eq:feature-allocation}. Combining the decoupled update $\mathbf{D}_{a,b}$ with this shaped weight decay and Muon's shape scaling $s$ defines the MuonT update
\begin{equation}
\Delta \mathbf{W}=-\eta\left(
s\,\polar(\mathbf{M} \mathbf{R}_a)\mathbf{R}_b
+\lambda \mathbf{W} \mathbf{R}_b^2
\right).
\label{eq:muont}
\end{equation}
Setting $a=b=0$ (with $\mathbf{R}_0=\mathbf{I}_{d_{\mathrm{in}}}$) recovers Muon. In Section~\ref{sec:outer-decay}, we ablate this design choice by varying the outer and weight-decay exponents independently.

\subsection{Practical Implementation}\label{sec:implementation}

We now turn the static construction of Sections~\ref{sec:coordinates} and~\ref{sec:split} into a practical algorithm, summarized for MuonT in Algorithm~\ref{alg:muont}.

\paragraph{Online estimation of input statistics and factors.}
During training, we maintain an online estimate of each layer's input second moment from sampled activations. At step $t$, given $k_t\geq 1$ sampled input vectors stacked as rows of $\mathbf{X}_t\in\mathbb{R}^{k_t\times d_{\mathrm{in}}}$, we update this estimate via an exponential moving average with decay rate $\rho\in[0,1)$, starting from $\mathbf{C}_0=\mathbf{0}$,
\[
\mathbf{C}_t=\rho \mathbf{C}_{t-1}+(1-\rho)\frac{\mathbf{X}_t^\top \mathbf{X}_t}{k_t}.
\]
Assuming $\tr(\mathbf{C}_t)>0$ (clamped from below by a small positive constant in code), we form the damped factor $\mathbf{H}_{\alpha,t}$ and its normalized counterpart $\mathbf{R}_{\alpha,t}$ for any exponent $\alpha\geq 0$,
\begin{equation}
\mathbf{A}_t=\frac{d_{\mathrm{in}}\,\mathbf{C}_t}{\tr(\mathbf{C}_t)}+\epsilon \mathbf{I}_{d_{\mathrm{in}}},
\qquad
\mathbf{H}_{\alpha,t}=\mathbf{A}_t^{-\alpha},
\qquad
\mathbf{R}_{\alpha,t}=\frac{\sqrt{d_{\mathrm{in}}}\,\mathbf{H}_{\alpha,t}}{\|\mathbf{H}_{\alpha,t}\|_F},
\label{eq:toner-factors}
\end{equation}
where $\epsilon>0$ is a damping constant. Dividing $\mathbf{C}_t$ by its mean eigenvalue $\tr(\mathbf{C}_t)/d_{\mathrm{in}}$ removes dependence on the overall input scale (and cancels the $1-\rho^t$ bias correction) and lets $\epsilon$ cap amplification along small-eigenvalue directions. Normalizing $\mathbf{R}_{\alpha,t}$ ensures $\tr(\mathbf{R}_{\alpha,t}^2)/d_{\mathrm{in}}=1$. For $\mathbf{R}_{b,t}$, this preserves both the mean directional decay coefficient $\lambda$ and, under exact orthogonalization with full-column-rank momentum, the Frobenius norm of Muon's polar update. In our experiments, we set $\epsilon=10^{-3}$; for MuonT we use $\rho=0.938$ on Marin and $\rho=0.95$ on modded-nanoGPT, whereas for AdamT we use $\rho=0.938$ on both benchmarks (Appendix~\ref{app:scaling}).

\paragraph{MuonT.}
Because the input factors vary across steps, Algorithm~\ref{alg:muont} accumulates Nesterov momentum in the original coordinates (initialized at $\mathbf{P}_0=\mathbf{0}$) and multiplies by the current inner factor $\mathbf{H}_{a,t}$ before orthogonalization. We pass the unnormalized factor $\mathbf{H}_{a,t}$ into Newton--Schulz $\mathrm{NS}(\cdot)$ (Section~\ref{sec:baselines}), since positive scalar factors cancel in the exact polar factor (and approximately in finite Newton--Schulz, whose initial Frobenius normalization uses a small additive stabilizer). We apply Toner only to hidden weight matrices and keep AdamW for embeddings, the output head, and normalization parameters, as in standard Muon training.

\begin{algbox}[!t]
\centering
\begin{minipage}{0.82\linewidth}
\begin{algorithm}[H]
\caption{MuonT with inner and outer exponents $(a,b)$}\label{alg:muont}
\begin{algorithmic}[1]
\Require Weights $\mathbf{W}_t\in\mathbb{R}^{d_{\mathrm{out}}\times d_{\mathrm{in}}}$, gradient $\mathbf{G}_t$, sampled inputs $\mathbf{X}_t\in\mathbb{R}^{k_t\times d_{\mathrm{in}}}$
\Require State $(\mathbf{C}_{t-1},\mathbf{P}_{t-1})$, hyperparameters $(\eta_t,\lambda,\mu,\rho,\epsilon,a,b)$
\State $\mathbf{C}_t \gets \rho \mathbf{C}_{t-1}+(1-\rho)\mathbf{X}_t^\top \mathbf{X}_t/k_t$
\State Form $\mathbf{H}_{a,t}$ and $\mathbf{R}_{b,t}$ by Eq.~\eqref{eq:toner-factors}
\State $\mathbf{P}_t \gets \mu \mathbf{P}_{t-1}+\mathbf{G}_t$
\State $\mathbf{M}_t \gets \mathbf{G}_t+\mu \mathbf{P}_t$
\State $\mathbf{D}_t \gets \mathrm{NS}(\mathbf{M}_t\mathbf{H}_{a,t})\,\mathbf{R}_{b,t}$
\State $\mathbf{W}_{t+1} \gets \mathbf{W}_t-\eta_t\bigl(s\mathbf{D}_t+\lambda \mathbf{W}_t\mathbf{R}_{b,t}^2\bigr)$, where $s=\sqrt{\max(1,d_{\mathrm{out}}/d_{\mathrm{in}})}$
\State \Return $\mathbf{W}_{t+1}$ and state $(\mathbf{C}_t,\mathbf{P}_t)$
\end{algorithmic}
\end{algorithm}
\end{minipage}
\end{algbox}

\begin{figure}[!htbp]
\centering\includegraphics[width=\paperfigwidth]{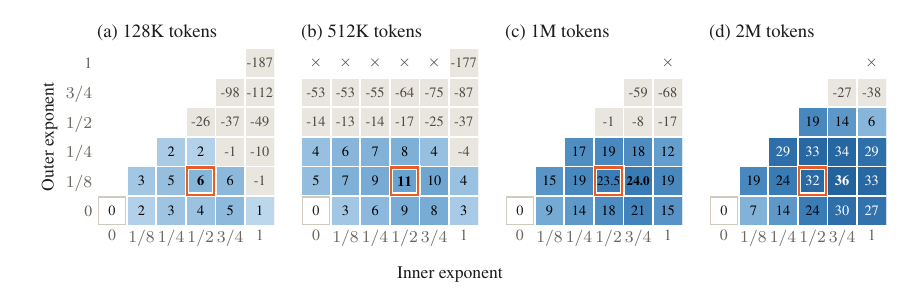}
\caption{\textbf{Inner and outer exponents on modded-nanoGPT (162M parameters, 1.7B tokens).} Cells show the validation loss reduction relative to Muon $(0,0)$ in millinats per token, with each pair and the Muon baseline evaluated at their own best tested learning rates (one run per setting). Blue cells have lower loss than Muon, with darker blue for larger reductions, and gray cells have higher loss. Crosses mark pairs for which all tested learning rates diverged, and blank cells mark untested pairs. The best pair is in bold, and the orange box marks $(1/2,1/8)$.}
\label{fig:strengths}
\end{figure}

To evaluate how inner and outer exponents $(a,b)$ behave across batch sizes and learning rates, we sweep $a$ and $b$ in Algorithm~\ref{alg:muont} on modded-nanoGPT \citep{jordan2024modded} trained on FineWeb \citep{fineweb} across four batch sizes and three learning rates (Appendix~\ref{app:strength-details}). The best pairs combine strong inner preconditioning with mild outer scaling (Figure~\ref{fig:strengths}). When each pair is evaluated at its best tested learning rate, $(1/2,1/8)$ achieves the lowest validation loss at batch sizes of 128K and 512K tokens, and $(3/4,1/8)$ at 1M and 2M tokens. Across all 12 combinations of batch size and learning rate, $(1/2,1/8)$ achieves lower validation loss than every completed equal-exponent run. In particular, with the outer exponent fixed at $1/8$ and the weight decay rule unchanged, increasing the inner exponent from $1/8$ to $1/2$ lowers validation loss in all 12 settings. The resulting configuration stays within 3.7 millinats per token of the best tested pair at the same learning rate (Appendix Figure~\ref{fig:strengths-all}). We therefore retain $(a,b)=(1/2,1/8)$ as our default configuration for MuonT (initially identified at a batch size of 128K tokens; Appendix~\ref{app:strength-details}) and use it without retuning across all model sizes in Section~\ref{sec:experiments}.

\paragraph{Extension to AdamW.}
Motivated by the coordinate transformation and shaped weight decay of Section~\ref{sec:coordinates}, we extend Toner to AdamW to obtain AdamT. Using the online factors of Eq.~\eqref{eq:toner-factors} with equal $(1/4,1/4)$ exponents, AdamT keeps the first moment in original coordinates, accumulates the second moment from transformed gradients, and explicitly normalizes the mapped-back adaptive update to preserve its Frobenius norm (Appendix~\ref{sec:adamt} gives the full algorithm and pretraining results).

For both MuonT and AdamT, we provide a \href{https://github.com/mohamad-amin/Toner/blob/90a2a6775c89aee0ccd71b8cc446788fab6853ac/src/toner/reference.py}{PyTorch reference implementation} and a \href{https://github.com/mohamad-amin/Toner/blob/90a2a6775c89aee0ccd71b8cc446788fab6853ac/docs/FAST.md}{CUDA implementation} that overlaps input-statistic accumulation and factor computation with backpropagation (Section~\ref{sec:overhead}).

\FloatBarrier
\section{Experiments}\label{sec:experiments}

We evaluate Toner across language-model pretraining benchmarks and measure its system overhead. Section~\ref{sec:marin-exp} evaluates MuonT on Marin across model sizes, batch sizes, extended token budgets, and fixed-budget schedules with fewer updates, while Appendix~\ref{sec:adamt} reports the base-budget AdamT comparisons. Section~\ref{sec:fineweb-exp} compares MuonT and AdamT against five tuned baselines on the modded-nanoGPT FineWeb benchmark, and Section~\ref{sec:overhead} reports runtime and memory overhead.

\subsection{Pretraining on Marin}\label{sec:marin-exp}

\paragraph{Setup and evaluation.}
We compare MuonT with Muon on Marin's Llama-style models \citep{marin,wen2025} with 130M, 300M, 520M, and 1.2B non-embedding parameters (see Appendix~\ref{app:scaling} for architecture and training-data details). For each model, we vary the batch size at a fixed base budget of roughly 20 tokens per non-embedding parameter \citep{hoffmann2022} (from 2.68B to 24.16B tokens). We evaluate final cross-entropy loss on held-out C4 text \citep{raffel2020} from Paloma \citep{paloma}. Throughout this section, a batch size of 1M denotes $2^{20}$ tokens.

We tune Muon first. Starting from Marin's reference settings, we transfer hyperparameters across batch sizes following \citet{dang2026} and refine the locally trained 130M--520M baselines by coordinate search. For MuonT, we apply a fixed rule across all model and batch sizes without per-setting retuning. Specifically, we use exponents $(1/2,1/8)$, set MuonT's learning rate for hidden weight matrices to $\sqrt{2}$ times that of Muon, and keep the weight decay coefficient $\lambda$ and all other hyperparameters unchanged.\footnote{We use Marin's published JAX runs for Muon at 520M/0.5M and 1.2B/1M, and the 300M/0.5M Muon control uses a different embedding initialization. At 1.2B, the 2M and 8M Muon baselines use transferred settings. At 4M, we report the lower-loss run of two Muon candidates, while MuonT applies the $\sqrt{2}$ rule to the transferred baseline learning rate and keeps its weight decay (Appendix~\ref{app:opt}, Table~\ref{tab:muon-hp}).} We provide code, data-preparation scripts, and training configurations for the \href{https://github.com/mohamad-amin/Toner/tree/90a2a6775c89aee0ccd71b8cc446788fab6853ac/reproduce/marin}{Marin scaling study}.

To express validation-loss improvements in terms of sample efficiency, we estimate the token budget $\widehat N_{\mathrm{base}}(L_T;B)$ that the baseline requires, at the same batch size $B$ and with a completed learning-rate schedule, to reach Toner's final validation loss $L_T$. At the reference batch size, we use the reference-batch loss curve directly. At other batch sizes, we obtain $\widehat N_{\mathrm{base}}(L_T;B)$ by fitting a power-law curve when multiple baseline budgets are measured at batch size $B$; where only a single baseline budget is available, we combine the reference-batch loss curve with the relationship between training length and batch efficiency estimated on the 130M model (Appendix~\ref{app:efficiency}, Table~\ref{tab:estimators}). For a Toner run trained on $N_T$ tokens, the estimated token saving is $1-N_T/\widehat N_{\mathrm{base}}(L_T;B)$.

\begin{figure}[!htbp]
\centering\includegraphics[width=0.9\paperfigwidth]{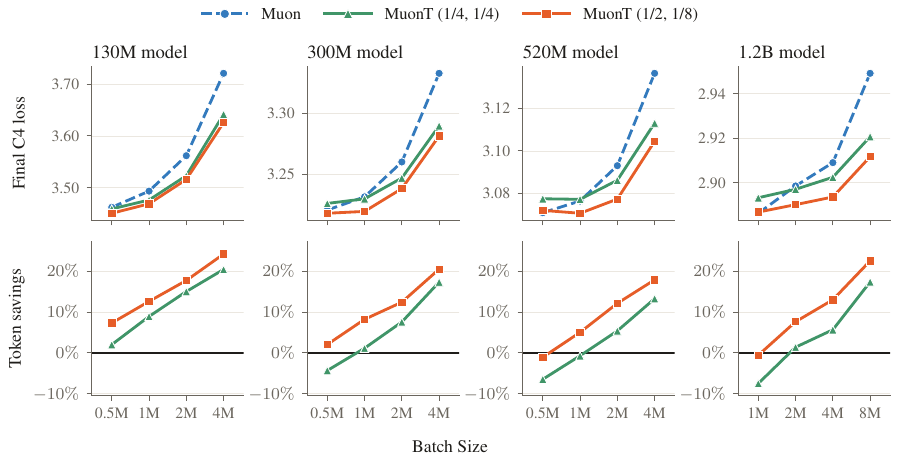}
\caption{\textbf{MuonT and Muon on Marin.} The top row shows final C4 validation loss in nats per token at each model's base token budget (2.68B--24.16B tokens; vertical scales differ across models). The bottom row shows estimated token savings relative to Muon at the same batch size (Appendix~\ref{app:efficiency}).}
\label{fig:scaling-savings}
\end{figure}

\paragraph{Scaling across model and batch sizes.}
The advantage of MuonT $(1/2,1/8)$ over Muon grows with batch size at all four model sizes (Figure~\ref{fig:scaling-savings}), consistent with earlier findings on optimizer choice and batch efficiency \citep{shallue2019,zhang2019}. MuonT $(1/2,1/8)$ lowers final C4 validation loss in 14 of 16 comparisons and closely matches Muon at the smallest tested batch sizes for the 520M and 1.2B models. At a batch size of 4M tokens, estimated token savings range from 13\% to 24\%. On the 1.2B model at a batch size of 8M tokens, MuonT lowers validation loss from 2.9492 to 2.9117 nats per token. Extrapolating Muon's 1M reference loss curve under the batch-efficiency assumption in Appendix~\ref{app:efficiency} yields a matching budget of 31.18B tokens, an estimated 22.5\% token saving (20.1--26.4\% across alternative modeling assumptions; Appendix Table~\ref{tab:sensitivity}).

The preference for unequal exponents observed on modded-nanoGPT carries over to Marin. Across all 16 model and batch-size comparisons, MuonT $(1/2,1/8)$ achieves lower final C4 validation loss than equal-exponent MuonT $(1/4,1/4)$ (using the same learning rate in all comparisons except 130M/0.5M; Appendix~\ref{app:opt}), including gains of 6.4--9.0 millinats per token at 1.2B parameters (Appendix Table~\ref{tab:large}). Section~\ref{sec:analysis} tests whether this advantage persists on Marin 130M when learning rates are tuned separately for each configuration. For AdamW, AdamT likewise improves on AdamW in all eight Marin comparisons across 130M, 300M, and 520M parameters (Appendix~\ref{sec:adamt}). Appendix~\ref{app:additional-histories} provides training and validation learning curves for both optimizer families.

\begin{figure}[!t]
\centering\includegraphics[width=0.9\paperfigwidth]{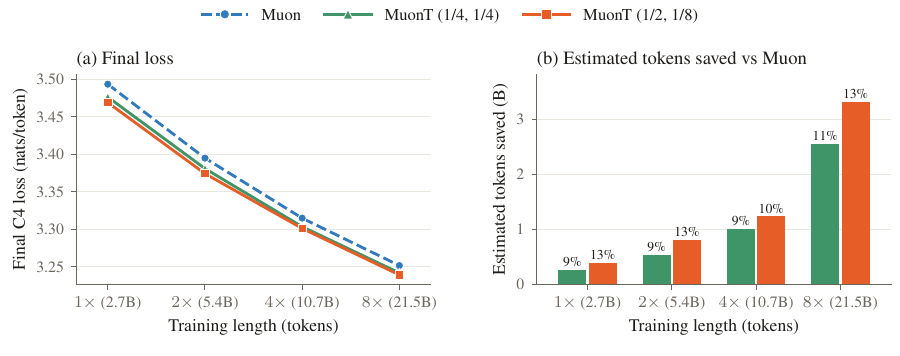}
\caption{\textbf{Overtraining Marin 130M up to $8\times$ the base budget (2.68B to 21.47B tokens).} The batch size scales roughly with $\sqrt{N}$ from 1M to 2.81M tokens. In (b), bar heights show estimated tokens saved relative to Muon at the same validation loss and batch size, with percentage savings labeled above each bar.}
\label{fig:training-length}
\end{figure}

\paragraph{Longer training budgets.}
Optimizer gains can fade with longer training \citep{wen2025}. We therefore extend the Marin 130M runs eightfold, from 2.68B to 21.47B tokens. Following estimates of critical batch-size growth \citep{zhang2024,bergsma2025}, we scale the batch size roughly with $\sqrt{N}$, from 1M to 2.81M tokens. As the training budget grows, the validation loss gap narrows, but each additional token also reduces Muon's loss by less. Estimated token savings remain at 10--13\% for MuonT $(1/2,1/8)$ and 9--11\% for equal-exponent MuonT $(1/4,1/4)$ (Figure~\ref{fig:training-length}).\footnote{With the batch size fixed at 1M tokens, estimated token savings for equal-exponent MuonT $(1/4,1/4)$ fall from about 9\% at $1\times$ to 3\% at $4\times$ (Appendix~\ref{app:efficiency}; Appendix Figures~\ref{fig:hist-muon-val} and~\ref{fig:hist-long}).}

\begin{figure}[!htbp]
\centering\includegraphics[width=0.9\paperfigwidth]{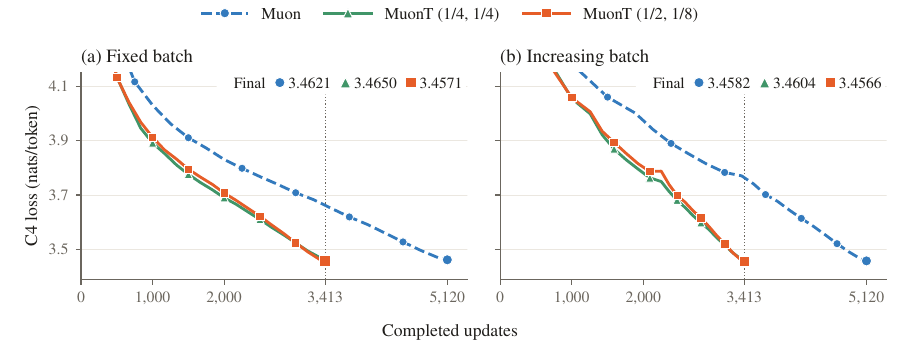}
\caption{\textbf{Training Marin 130M with fewer updates (2.68B tokens).} Muon uses (a) a fixed batch size of 0.5M tokens or (b) batch sizes of 0.25M, 0.5M, and 0.75M tokens that step up after roughly 35\% and 65\% of updates. Both MuonT variants use $1.5\times$ these batch sizes and finish at the dotted line (rounding to complete updates changes token counts by less than 0.02\% within each comparison).}
\label{fig:iterations}
\end{figure}

\paragraph{Training with fewer updates.}
With enough parallelism, larger batch sizes can shorten training by reducing the number of sequential updates \citep{mccandlish2018}. On Marin 130M, we fix the budget at approximately 2.68B tokens and train MuonT with a 50\% larger batch size than Muon. MuonT $(1/2,1/8)$ takes one-third fewer updates (3,413 versus 5,120) and reaches lower final C4 validation loss under both fixed and increasing batch-size schedules (Figure~\ref{fig:iterations}), whereas equal-exponent MuonT $(1/4,1/4)$ trails Muon slightly. On Marin 1.2B (24.16B tokens), MuonT $(1/2,1/8)$ at a batch size of 4M tokens also reaches lower validation loss than Muon at 2M tokens (2.8936 versus 2.8986 nats per token) in half as many updates.\footnote{Each comparison uses a single run per setting, varies both the optimizer and the batch size, and does not estimate the critical batch size.}

\FloatBarrier
\subsection{FineWeb Benchmark on Modded-NanoGPT}\label{sec:fineweb-exp}

\begin{figure}[!htbp]
\centering\includegraphics[width=0.9\paperfigwidth]{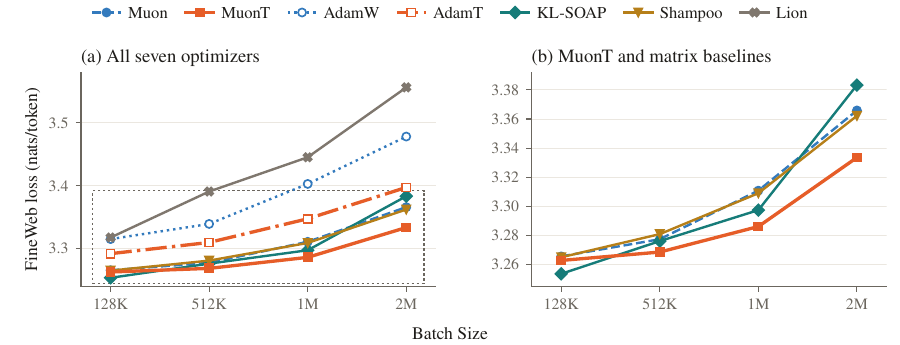}
\caption{\textbf{Modded-nanoGPT FineWeb benchmark (162M parameters, 1.70B tokens).} Panel (b) shows MuonT and the three matrix baselines over the loss range marked in (a). Reference curves reproduce the published weight-decay results from Table~11 of \citet{dang2026} (where KL-SOAP is listed as KL-SOAP-W and abbreviated as SOAP in their Figure~1). MuonT uses exponents $(1/2,1/8)$ at the best of three learning rates per batch size, and AdamT uses equal $(1/4,1/4)$ exponents with one or two runs per setting (Appendix~\ref{sec:adamt}).}
\label{fig:fineweb}
\end{figure}

On FineWeb, we compare MuonT and AdamT against Muon, AdamW, KL-SOAP \citep{lin2026klsoap}, Shampoo, and Lion \citep{chen2023lion} across batch sizes from 128K to 2M tokens. We use the tuned baselines from Table~11 of \citet{dang2026} and the modded-nanoGPT setup from Section~\ref{sec:implementation} and Appendix~\ref{app:nanogpt}. As on Marin, MuonT's advantage over Muon grows with batch size, from 2.8 millinats per token at 128K to 32.4 at 2M (Figure~\ref{fig:fineweb}). KL-SOAP achieves the lowest validation loss at 128K, whereas MuonT outperforms all five published baselines at 512K, 1M, and 2M. AdamT likewise improves on AdamW at all four batch sizes, from 23.1 millinats per token at 128K to 80.8 at 2M (Figure~\ref{fig:fineweb}(a); Appendix~\ref{sec:adamt}). To compare with the published baselines, we use the benchmark's original sequence order. In separate local control runs at fixed Muon settings and seed, shuffling sequences across training shards lowers Muon's validation loss by 13--18 millinats per token, and MuonT still improves on Muon at all four batch sizes using settings transferred from a separate original-order search (Appendix~\ref{app:order}). Code and training configurations are available for \href{https://github.com/mohamad-amin/Toner/tree/90a2a6775c89aee0ccd71b8cc446788fab6853ac/reproduce/nanogpt}{selected modded-nanoGPT runs}.

\subsection{Runtime and Memory Overhead}\label{sec:overhead}

Whether Toner's sample-efficiency gains translate into wall-clock savings depends on the cost of each update. For a hidden weight matrix $\mathbf{W}\in\mathbb{R}^{d_{\mathrm{out}}\times d_{\mathrm{in}}}$, Toner estimates the input second moment from $k_t$ sampled token positions at a cost of $O(k_t d_{\mathrm{in}}^2)$ per step. Computing the preconditioning factors takes $O(d_{\mathrm{in}}^3)$ work (via eigendecomposition or a fixed number of refinement iterations), and applying them takes $O(d_{\mathrm{out}} d_{\mathrm{in}}^2)$. Larger batch sizes spread these last two costs over more tokens, whereas the cost of estimating the second moment grows with the number of sampled positions $k_t$.

Projections that share inputs, such as query, key, and value, reuse one $d_{\mathrm{in}}\times d_{\mathrm{in}}$ statistic and its factors. Since the forward pass supplies the inputs, our implementation overlaps factor computation with the final microbatch's backward pass and refines matrix powers in a cached eigenbasis (Appendix~\ref{app:runtime}). Related approaches use asynchronous preconditioner computation and infrequent eigenbasis updates \citep{anil2020,eschenhagen2025}. For Marin 1.2B at a batch size of 4M tokens, accumulating input Gram matrices in chunks reduces the sampled-row buffer from 23.46 to 1.47\,GiB per GPU (Appendix~\ref{app:runtime}). On this model and batch size, training MuonT on 24.16B tokens takes 17 minutes longer than Muon (a 1.8\% increase in total training time) and increases peak allocated GPU memory by 10.5\% (Table~\ref{tab:cost}). The 1.2\% increase in median step time is small compared with the separately estimated 13.0\% token saving relative to the best-loss Muon control at the same model and batch size (Appendix Table~\ref{tab:large}).

\begin{table}[!htbp]
\centering
\begin{tabular}{lrrr}
\toprule
 & Muon & MuonT & Change\\
\midrule
Total training time & 15\,h 53\,min & 16\,h 10\,min & $+1.8\%$\\
Median step time & 9.734\,s & 9.847\,s & $+1.2\%$\\
Median throughput (tokens/s) & 430,899 & 425,942 & $-1.2\%$\\
Peak allocated GPU memory & 62.45\,GiB & 69.02\,GiB & $+10.5\%$\\
\bottomrule
\end{tabular}
\caption{\textbf{Training cost on Marin 1.2B at a batch size of 4M tokens.} We timed one run per optimizer on the same eight-H200 node across 5,760 updates (24.16B tokens) on different dates and code revisions. Total time includes compilation and evaluation; median step time and throughput are measured over ten-step windows after the first 100 updates, and peak PyTorch memory allocation is reported on rank~0. The timed Muon run reached a validation loss of 2.9092, whereas the 13.0\% token-saving estimate uses the lower-loss Muon control at 2.9090 (Appendix~\ref{app:runtime}).}
\label{tab:cost}
\end{table}

\section{Ablations}\label{sec:analysis}

\subsection{Learning-Rate Sweeps on Marin}

\begin{figure}[!t]
\centering\includegraphics[width=0.9\paperfigwidth]{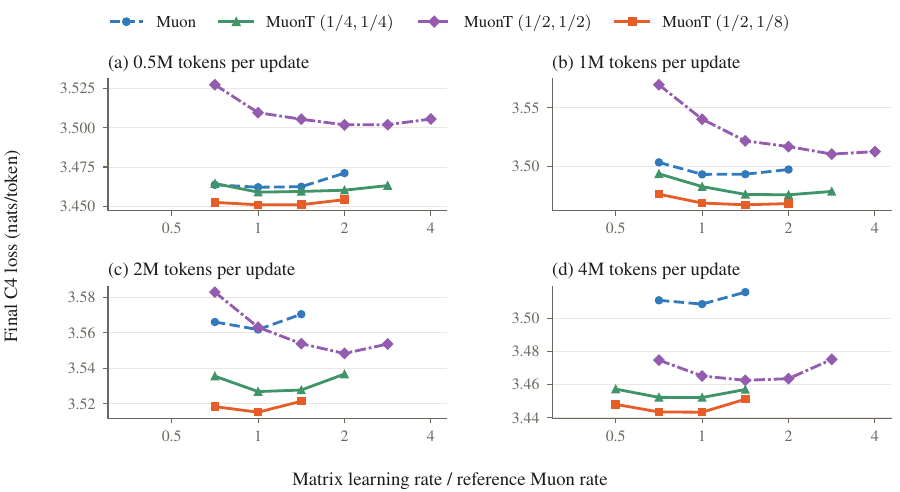}
\caption{\textbf{Learning-rate sweeps on Marin 130M.} Each point is one run. The horizontal axis shows the learning rate for hidden weight matrices relative to Muon's reference rate ($0.016$, $0.016$, $0.032$, and $0.045255$ in (a)--(d), respectively). We train for 2.68B tokens in (a)--(c) and 5.37B tokens in (d). The vertical scales differ across panels.}
\label{fig:marin-lr-full}
\end{figure}

Setting MuonT's learning rate to $\sqrt{2}$ times that of Muon (Section~\ref{sec:marin-exp}) may favor one exponent pair over another. We therefore tune the learning rate $\eta$ for hidden weight matrices separately for Muon and three MuonT variants on Marin 130M (69 runs, Figure~\ref{fig:marin-lr-full}). At each batch size, we fix the auxiliary AdamW learning rate and adjust the weight decay coefficient $\lambda$ to keep $\eta\lambda$ constant.\footnote{In the Marin scaling study, we multiply the starting Muon configuration's learning rate by $\sqrt{2}$ and retain its weight decay coefficient. The modded-nanoGPT sweeps in Section~\ref{sec:implementation} also fix $\lambda$ across learning rates at each batch size.}

At each configuration's best tested learning rate, MuonT $(1/2,1/8)$ achieves lower final C4 validation loss than MuonT $(1/4,1/4)$ by 8--12 millinats per token and outperforms MuonT $(1/2,1/2)$ at all four batch sizes. The advantage over MuonT $(1/4,1/4)$ also holds at all 15 combinations of batch size and learning rate tested for both variants.

\subsection{Outer Scaling and Shaped Weight Decay}\label{sec:outer-decay}

\begin{figure}[t]
\centering\includegraphics[scale=1]{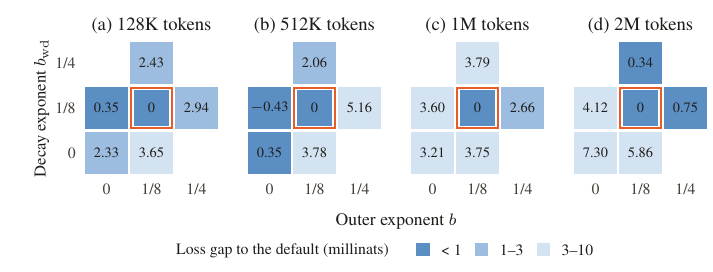}
\caption{\textbf{Outer scaling and shaped weight decay on modded-nanoGPT ($a=1/2$).} Each cell shows the final FineWeb validation loss minus that of the default MuonT configuration (orange box, $b=b_{\mathrm{wd}}=1/8$) at the same batch size, in millinats per token; darker blue marks pairs closer to the default. We report one final loss per tested pair at each batch size, and blank cells mark untested pairs.}
\label{fig:decay}
\end{figure}

In Eq.~\eqref{eq:muont}, MuonT uses the same factor $\mathbf{R}_b$ to rescale the orthogonalized update and to shape weight decay. To separate these effects, we give the decay term $\lambda \mathbf{W} \mathbf{R}_{b_{\mathrm{wd}}}^2$ its own exponent $b_{\mathrm{wd}}$. Setting $b_{\mathrm{wd}}=0$ gives uniform weight decay, while $b_{\mathrm{wd}}=b$ recovers MuonT. We vary $b$ and $b_{\mathrm{wd}}$ independently on modded-nanoGPT, with $a=1/2$ (Figure~\ref{fig:decay}). Within each batch size, we keep the learning rate and the scalar weight decay coefficient $\lambda$ fixed.

At $b=1/8$, setting $b_{\mathrm{wd}}=b$ gives lower final FineWeb validation loss than either $b_{\mathrm{wd}}=0$ or $b_{\mathrm{wd}}=1/4$ at all four batch sizes. The improvement over uniform decay ranges from 3.65 to 5.86 millinats per token.

The effect of outer scaling depends on how we apply weight decay. With shaped weight decay ($b_{\mathrm{wd}}=1/8$), increasing $b$ from $0$ to $1/8$ has little effect at batch sizes of 128K and 512K tokens but lowers validation loss by 3.60 and 4.12 millinats per token at 1M and 2M, respectively. With uniform weight decay ($b_{\mathrm{wd}}=0$), the same change raises loss by 0.54 millinats per token at a batch size of 1M tokens and lowers it only at 2M tokens. Across the four batch sizes, the difference ranges from 1.67 to 4.14 millinats per token in favor of shaped weight decay. These results support our choice to use the same factor $\mathbf{R}_{1/8}$ for outer scaling and shaped weight decay in MuonT.

\section{Related Work}\label{sec:related}

\paragraph{Input-based preconditioning.}
Decorrelating inputs can improve conditioning and accelerate gradient descent \citep{lecun1998}. \citet{desjardins2015} whiten centered layer inputs through a change of coordinates that preserves the network's output. A related approach is to precondition the gradient at each layer, which has also been studied theoretically in models of feature learning and self-attention \citep{zhang2025concurrence,goel2026hera}.

For a linear layer, K-FAC \citep{martens2015,eschenhagen2023} approximates the Fisher block in natural gradient descent \citep{amari1998} by $\mathbf{C}\otimes \mathbf{C}_{\boldsymbol{\delta}}$. Here $\mathbf{C}=\E[\mathbf{x}\mathbf{x}^\top]$ is the input second moment and $\mathbf{C}_{\boldsymbol{\delta}}=\E[\boldsymbol{\delta}\boldsymbol{\delta}^\top]$ is the second moment of the gradient $\boldsymbol{\delta}$ with respect to the layer output under the model's predictive distribution. With invertible factors and no damping, the preconditioned gradient is $\mathbf{C}_{\boldsymbol{\delta}}^{-1}\mathbf{G}\mathbf{C}^{-1}$. FOOF \citep{benzing2022} uses only the input factor and derives $\mathbf{G}\mathbf{C}^{-1}$ in the undamped case by fitting the change in layer outputs to a gradient step in output space. We can recover the same direction through input whitening. With $\mathbf{R}=\mathbf{C}^{-1/2}$, the transformed inputs $\mathbf{R}\mathbf{x}$ have identity second moment, and applying SGD in the transformed coordinates of Section~\ref{sec:coordinates} gives $\mathbf{G}\mathbf{R}^2=\mathbf{G}\mathbf{C}^{-1}$.

\pagebreak[3]
\begin{samepage}
\paragraph{Activation-aware Muon variants.}
Orthogonalization generally breaks this equivalence. With $\mathbf{R}=\mathbf{C}^{-1/2}$ fixed, preconditioning each gradient by $\mathbf{C}^{-1}$ gives the Muon direction $\polar(\mathbf{M}\mathbf{R}^2)$, whereas applying Muon in transformed coordinates and mapping the step back gives $\polar(\mathbf{M}\mathbf{R})\mathbf{R}$ (Section~\ref{sec:split}).

Newton--Muon \citep{du2026} and DoPr-Muon \citep{zhang2026dopr} follow the first approach. Both precondition each gradient with a regularized inverse of the input second moment before accumulating momentum.\footnote{We compare two Newton--Muon adaptations with MuonT $(1/4,1/4)$ on modded-nanoGPT in Appendix Table~\ref{tab:newton-port}. In both adaptations, we precondition the accumulated momentum just before orthogonalization.} DoPr-AdamW passes the same preconditioned gradients to AdamW.

An earlier update proposed by Ali Jadbabaie and implemented in Marin by Kaiyue Wen \citep{marinpr} follows the second approach. The Marin implementation uses a damped inverse square root, normalizes the update in Frobenius norm, and applies ordinary weight decay.

GO-MUON \citep{che2026} also applies the same input factor $\mathbf{F}_R$ before and after orthogonalization, with an additional left factor $\mathbf{F}_L$ estimated from output gradients. Both factors are inverse fourth roots of regularized second moments. Before Frobenius normalization, its direction is $\mathbf{F}_L\polar(\mathbf{F}_L \mathbf{M} \mathbf{F}_R)\mathbf{F}_R$. Setting $\mathbf{F}_L=\mathbf{I}$ and $\mathbf{F}_R=\mathbf{R}$ recovers the equal-exponent direction $\polar(\mathbf{M}\mathbf{R})\mathbf{R}$ in Section~\ref{sec:split}. In both methods, the same input factor controls two distinct operations. MuonT constructs its inner and outer factors from the same input second moment, allows their exponents to differ, and uses the outer factor to shape weight decay.

\end{samepage}
\paragraph{Structured matrix preconditioning.}
Preconditioned spectral descent \citep{carlson2015} applies the same elementwise scaling before and after orthogonalization. In the equal-exponent update $\polar(\mathbf{M}\mathbf{R})\mathbf{R}$ of Section~\ref{sec:split}, right multiplication by $\mathbf{R}$ plays the same role. The corresponding weighted spectral norm $\|\mathbf{D}\mathbf{R}^{-1}\|_{\mathrm{op}}$ is a special case of the preconditioned matrix norms of \citet{veprikov2025}.

A preconditioner acting on the input dimension can be estimated from either layer inputs or weight gradients. Building on full-matrix AdaGrad \citep{duchi2011}, Shampoo \citep{gupta2018} and SOAP \citep{vyas2024} construct preconditioners from gradient Gram matrices $\mathbf{G}_t\mathbf{G}_t^\top$ and $\mathbf{G}_t^\top \mathbf{G}_t$. For a single input $\mathbf{x}$, the weight gradient $\mathbf{G}=\boldsymbol{\delta} \mathbf{x}^\top$ gives $\mathbf{G}^\top \mathbf{G}=\|\boldsymbol{\delta}\|_2^2\mathbf{x}\mathbf{x}^\top$. Thus the right Gram matrix depends on the output gradient $\boldsymbol{\delta}$, whereas K-FAC and Toner estimate $\mathbf{C}$ from layer inputs alone. Toner preconditions only the input dimension. In MuonT, for example, both the inner and outer factors act on the right. Such one-sided preconditioning can reduce both memory and computational costs \citep{an2025}. \citet{xie2025} show that one-sided Shampoo can also outperform full-matrix AdaGrad on quadratic objectives. Mousse \citep{mousse2026} constructs preconditioners from gradient Gram matrices and applies them before and after orthogonalization with a shared exponent. The authors study trace normalization, find that an exponent of $1/8$ outperforms $1/4$, and show that one-sided preconditioning can perform comparably to two-sided preconditioning. MuonT uses layer inputs to construct its preconditioners and decouples the two exponents. Our experiments favor a similarly mild outer exponent but a substantially stronger inner exponent (Section~\ref{sec:implementation}).

A fixed linear preconditioner commutes with momentum accumulation. When the preconditioner changes during training, the order determines which factors act on past gradients. MuonT applies the current inner factor to the accumulated momentum (Section~\ref{sec:implementation}). Mousse follows the same order, whereas FISMO \citep{xu2026} whitens each gradient before accumulating momentum. Both methods reapply their factors after orthogonalization. MN-Muon \citep{parshakova2026} also accumulates whitened gradients but uses the orthogonalized momentum directly. Other variants rescale the momentum \citep{liu2026muon2,chang2026}, the orthogonalized update \citep{si2025,li2026normuon,sengupta2026}, or both \citep{wu2026malt}.

Elementwise squaring generally does not commute with a change of coordinates, even when the transformation is fixed. EKFAC \citep{george2018} estimates diagonal curvature from squared gradient components in K-FAC's eigenbasis. SOAP and AdamT both accumulate Adam's first moment in the original coordinates and its second moment from transformed gradients. SOAP uses an orthonormal basis estimated from Shampoo's gradient Gram matrices, so mapping the adaptive step back preserves its Frobenius norm. AdamT right-multiplies gradients by a factor proportional to $\mathbf{C}^{-1/4}$ (omitting damping). It applies the same factor to the adaptive step and explicitly rescales the result to preserve its Frobenius norm (Appendix~\ref{sec:adamt}).

\enlargethispage{.5\baselineskip}
\paragraph{Weight decay and batch efficiency.}
\looseness=-1
The effect of weight decay depends on the optimizer \citep{zhang2019decay}. \citet{xie2024implicit} show that when full-batch AdamW converges under their assumptions, its limit satisfies the first-order optimality conditions for an $\ell_\infty$-constrained problem. For Muon, \citet{chen2025spectral} derive a spectral norm constraint on the weight matrix. Both analyses consider uniform weight decay. In MuonT, we use the outer factor $\mathbf{R}_b$ to vary the decay rate across input eigendirections through the term $\lambda \mathbf{W}\mathbf{R}_b^2$. At $b=1/8$, shaped decay lowers validation loss relative to uniform decay at all four batch sizes in our ablation. The reduction is largest at 2M tokens per update (Section~\ref{sec:outer-decay}).

\begin{samepage}
Increasing the batch size can reduce the number of updates needed to reach a target loss \citep{mccandlish2018,shallue2019}. Preconditioning can raise the batch size at which these gains begin to diminish \citep{zhang2019}. In language-model pretraining, \citet{dang2026} find that the best optimizer can change with batch size even after tuning. We study how batch size affects the benefit of adding Toner to a given optimizer. At a fixed model size and token budget, the validation loss gains of MuonT over Muon and AdamT over AdamW generally grow with batch size (Section~\ref{sec:experiments} and Appendix~\ref{sec:adamt}).
\par
\end{samepage}

\begingroup
\setlength{\parskip}{3pt plus 0.5pt minus 2.5pt}
\section{Discussion and Conclusion}\label{sec:discussion}
\enlargethispage{.5\baselineskip}

\looseness=-1
We find that using layer input statistics to precondition Muon improves language-model pretraining, especially at larger batch sizes. With the same MuonT exponents $(1/2,1/8)$ across Marin models from 130M to 1.2B parameters, we obtain lower validation loss than with Muon in 14 of 16 comparisons. On Marin 130M, we hold the token budget fixed at 2.68B and use a 50\% larger batch for MuonT than for Muon. MuonT reaches lower validation loss in one-third fewer updates. We also observe that MuonT retains its advantage when we increase the token budget eightfold and scale up the batch size. Our smaller set of experiments suggests that input preconditioning also benefits AdamW (Appendix~\ref{sec:adamt}).

\begin{samepage}
Under exact orthogonalization with full-column-rank momentum, setting $b=1/2$ equalizes the contributions of input eigendirections to the expected squared output change (Eq.~\eqref{eq:feature-allocation}). Yet on Marin 130M, we obtain lower validation loss with $(1/2,1/8)$ than with $(1/2,1/2)$ at all four batch sizes after tuning the learning rate separately for each pair (Figure~\ref{fig:marin-lr-full}). We also find that $(1/2,1/8)$ outperforms $(1/4,1/4)$ across all four Marin model sizes (Figure~\ref{fig:scaling-savings}). Since $b$ also controls weight decay, we vary the outer and weight decay exponents independently on modded-nanoGPT. We find that outer scaling is more effective with shaped weight decay than with uniform decay (Section~\ref{sec:outer-decay}). Why MuonT's advantage over Muon grows with batch size remains open.

\paragraph{Limitations.}
We use one seed for most large-scale comparisons, so we cannot assess variability across seeds in those settings. For the 1.2B model, we use transferred learning rates for Muon at batch sizes of 2M and 8M tokens. We estimate token savings from fitted loss curves, and the estimate for the 1.2B model at 8M tokens per update requires extrapolation (Appendix~\ref{app:efficiency}). Our evaluation focuses on pretraining loss, which can mask differences in downstream performance \citep{liu2023same}.

\end{samepage}
\paragraph{Practical recommendations.}
For MuonT, we recommend starting with $(a,b)=(1/2,1/8)$ and shaping weight decay with the outer factor $\mathbf{R}_b$. To adapt a Muon configuration, we multiply its learning rate for hidden weight matrices by $\sqrt{2}$ and keep its scalar weight-decay coefficient $\lambda$ unchanged (Section~\ref{sec:marin-exp}). At larger batch sizes, we also suggest testing $a=3/4$ with $b=1/8$. On modded-nanoGPT at 1M and 2M tokens per update, this change slightly lowers validation loss at all three tested learning rates (Appendix Figure~\ref{fig:strengths-all}).
\par
\endgroup

\section*{Acknowledgments}
Mohamad Amin Mohamadi thanks Nikos Tsilivis, Marko Medvedev, Nicholas Roberts, and Sobhan Mohammadpour for informal discussions and feedback on the writing. Kaiyue Wen thanks Ali Jadbabaie for helpful discussions and for suggesting an earlier activation-aware Muon update, $\polar(\mathbf{M}\mathbf{C}^{-1/2})\mathbf{C}^{-1/2}$, that was implemented and tested in Marin \citep{marinpr}. Tianhao Wang acknowledges support from Google. We used generative AI tools to help draft and edit the manuscript, prepare plots from existing measurements, and check the submission files.
\clearpage
\bibliographystyle{abbrvnat}
\bibliography{references}

@misc{adam2015,
  author = {Diederik P. Kingma and Jimmy Ba},
  title = {{Adam: A Method for Stochastic Optimization}},
  year = {2015},
  howpublished = {ICLR. \href{https://arxiv.org/abs/1412.6980}{arXiv:1412.6980}}
}

@misc{adamw2019,
  author = {Ilya Loshchilov and Frank Hutter},
  title = {{Decoupled Weight Decay Regularization}},
  year = {2019},
  howpublished = {ICLR. \href{https://arxiv.org/abs/1711.05101}{arXiv:1711.05101}}
}

@misc{bergsma2025,
  author = {Shane Bergsma and Nolan Dey and Gurpreet Gosal and Gavia Gray and Daria Soboleva and Joel Hestness},
  title = {{Power Lines: Scaling Laws for Weight Decay and Batch Size in LLM Pre-training}},
  year = {2025},
  howpublished = {\href{https://arxiv.org/abs/2505.13738}{arXiv:2505.13738}}
}

@misc{bernstein2024,
  author = {Jeremy Bernstein and Laker Newhouse},
  title = {{Old Optimizer, New Norm: An Anthology}},
  year = {2024},
  howpublished = {\href{https://arxiv.org/abs/2409.20325}{arXiv:2409.20325}}
}

@misc{chen2023lion,
  author = {Xiangning Chen and Chen Liang and Da Huang and Esteban Real and Kaiyuan Wang and others},
  title = {{Symbolic Discovery of Optimization Algorithms}},
  year = {2023},
  howpublished = {NeurIPS. \href{https://arxiv.org/abs/2302.06675}{arXiv:2302.06675}}
}

@misc{che2026,
  author = {Tong Che},
  title = {{Second-Order Muon Done Right: A Principled Marriage of Spectral Geometry and Curvature}},
  year = {2026},
  howpublished = {\href{https://arxiv.org/abs/2608.09763}{arXiv:2608.09763}}
}

@misc{sengupta2026,
  author = {Biswa Sengupta and Jinhua Wang and L{\'e}o Maxime Brunswic},
  title = {{Equal Steps, Unequal Curvature: Where Muon's Update Goes Wrong}},
  year = {2026},
  howpublished = {\href{https://arxiv.org/abs/2611.24644}{arXiv:2611.24644}}
}

@misc{dang2026,
  author = {Xingyu Dang and Kaiyue Wen and Sadhika Malladi},
  title = {{The Best Optimizer Depends on Batch Size}},
  year = {2026},
  howpublished = {\href{https://arxiv.org/abs/2610.08975}{arXiv:2610.08975}}
}

@misc{dclm,
  author = {Jeffrey Li and Alex Fang and Georgios Smyrnis and Maor Ivgi and Matt Jordan and others},
  title = {{DataComp-LM: In search of the next generation of training sets for language models}},
  year = {2025},
  howpublished = {\href{https://arxiv.org/abs/2406.11794}{arXiv:2406.11794}}
}

@misc{du2026,
  author = {Zhehang Du and Weijie Su},
  title = {{The Newton-Muon Optimizer}},
  year = {2026},
  howpublished = {\href{https://arxiv.org/abs/2604.01472}{arXiv:2604.01472}}
}

@misc{fineweb,
  author = {Guilherme Penedo and Hynek Kydlíček and Ben Allal, Loubna and Anton Lozhkov and Margaret Mitchell and Colin Raffel and von Werra, Leandro and Thomas Wolf},
  title = {{The FineWeb Datasets: Decanting the Web for the Finest Text Data at Scale}},
  year = {2024},
  howpublished = {\href{https://arxiv.org/abs/2406.17557}{arXiv:2406.17557}}
}

@misc{gupta2018,
  author = {Vineet Gupta and Tomer Koren and Yoram Singer},
  title = {{Shampoo: Preconditioned Stochastic Tensor Optimization}},
  year = {2018},
  howpublished = {ICML. \href{https://arxiv.org/abs/1802.09568}{arXiv:1802.09568}}
}

@misc{jordan2024,
  author = {Keller Jordan and Yuchen Jin and Vlado Boza and Jiacheng You and Franz Cesista and Laker Newhouse and Jeremy Bernstein},
  title = {{Muon: An Optimizer for Hidden Layers in Neural Networks}},
  year = {2024},
  howpublished = {\url{https://kellerjordan.github.io/posts/muon/}}
}

@misc{jordan2024modded,
  author = {Keller Jordan and Jeremy Bernstein and Brendan Rappazzo and {@fernbear.bsky.social} and Boza, Vlado and others},
  title = {{modded-nanogpt: Speedrunning the NanoGPT baseline}},
  year = {2024},
  howpublished = {\url{https://github.com/KellerJordan/modded-nanogpt}}
}

@misc{eify2025shuffle,
  author = {{EIFY}},
  title = {Training data shuffling in {modded-nanoGPT}},
  year = {2025},
  howpublished = {\href{https://github.com/KellerJordan/modded-nanogpt/issues/174}{GitHub issue \#174}}
}

@misc{held2025shuffle,
  author = {Will Held and David Hall},
  title = {{Marin 32B Retrospective}},
  year = {2025},
  howpublished = {\href{https://marin.community/blog/2025/10/28/marin-32b-retro/}{Marin blog}, October 28}
}

@misc{lin2026klsoap,
  author = {Wu Lin and Scott C. Lowe and Felix Dangel and Runa Eschenhagen and Zikun Xu and Roger Grosse},
  title = {{Understanding and Improving Shampoo and SOAP via Kullback--Leibler Minimization}},
  year = {2026},
  howpublished = {\href{https://proceedings.iclr.cc/paper_files/paper/2026/hash/95a704bd2fdf8ef8242b4adcc7ce3c93-Abstract-Conference.html}{ICLR}}
}

@misc{liu2025,
  author = {Jingyuan Liu and Jianlin Su and Xingcheng Yao and Zhejun Jiang and Guokun Lai and others},
  title = {{Muon is Scalable for LLM Training}},
  year = {2025},
  howpublished = {\href{https://arxiv.org/abs/2502.16982}{arXiv:2502.16982}}
}

@misc{marin,
  author = {{Marin Community}},
  title = {{Marin: An Open Lab for Building Foundation Models}},
  year = {2025},
  howpublished = {\url{https://github.com/marin-community/marin}}
}

@misc{marinpr,
  author = {Kaiyue Wen},
  title = {{Marin implementation and experiments with activation-aware Muon (pull request 6538)}},
  year = {2026},
  howpublished = {\url{https://github.com/marin-community/marin/pull/6538}}
}

@misc{martens2015,
  author = {James Martens and Roger Grosse},
  title = {{Optimizing Neural Networks with Kronecker-factored Approximate Curvature}},
  year = {2015},
  howpublished = {ICML. \href{https://arxiv.org/abs/1503.05671}{arXiv:1503.05671}}
}

@misc{mccandlish2018,
  author = {Sam McCandlish and Jared Kaplan and Dario Amodei and {OpenAI Dota Team}},
  title = {{An Empirical Model of Large-Batch Training}},
  year = {2018},
  howpublished = {\href{https://arxiv.org/abs/1812.06162}{arXiv:1812.06162}}
}

@misc{mousse2026,
  author = {Yechen Zhang and Shuhao Xing and Junhao Huang and Kai Lv and Yunhua Zhou and Xipeng Qiu and Qipeng Guo and Kai Chen},
  title = {{Mousse: Rectifying the Geometry of Muon with Curvature-Aware Preconditioning}},
  year = {2026},
  howpublished = {\href{https://arxiv.org/abs/2603.09697}{arXiv:2603.09697}}
}

@misc{paloma,
  author = {Ian Magnusson and Akshita Bhagia and Valentin Hofmann and Luca Soldaini and Ananya Harsh Jha and others},
  title = {{Paloma: A Benchmark for Evaluating Language Model Fit}},
  year = {2024},
  howpublished = {\href{https://arxiv.org/abs/2312.10523}{arXiv:2312.10523}}
}

@misc{vyas2024,
  author = {Nikhil Vyas and Depen Morwani and Rosie Zhao and Mujin Kwun and Itai Shapira and David Brandfonbrener and Lucas Janson and Sham Kakade},
  title = {{SOAP: Improving and Stabilizing Shampoo using Adam}},
  year = {2025},
  howpublished = {\href{https://arxiv.org/abs/2409.11321}{arXiv:2409.11321}}
}

@misc{wen2025,
  author = {Kaiyue Wen and David Hall and Tengyu Ma and Percy Liang},
  title = {{Fantastic Pretraining Optimizers and Where to Find Them}},
  year = {2026},
  howpublished = {\href{https://arxiv.org/abs/2509.02046}{arXiv:2509.02046}}
}

@misc{zhang2019,
  author = {Guodong Zhang and Lala Li and Zachary Nado and James Martens and Sushant Sachdeva and George E. Dahl and Christopher J. Shallue and Roger Grosse},
  title = {{Which Algorithmic Choices Matter at Which Batch Sizes? Insights From a Noisy Quadratic Model}},
  year = {2019},
  howpublished = {NeurIPS. \href{https://arxiv.org/abs/1907.04164}{arXiv:1907.04164}}
}

@misc{zhang2019decay,
  author = {Guodong Zhang and Chaoqi Wang and Bowen Xu and Roger Grosse},
  title = {{Three Mechanisms of Weight Decay Regularization}},
  year = {2019},
  howpublished = {ICLR. \href{https://arxiv.org/abs/1810.12281}{arXiv:1810.12281}}
}

@misc{zhang2024,
  author = {Hanlin Zhang and Depen Morwani and Nikhil Vyas and Jingfeng Wu and Difan Zou and Udaya Ghai and Dean Foster and Sham Kakade},
  title = {{How Does Critical Batch Size Scale in Pre-training?}},
  year = {2025},
  howpublished = {\href{https://arxiv.org/abs/2410.21676}{arXiv:2410.21676}}
}

@misc{khona2026,
  author = {Mikail Khona and Aditya Vavre and Boxiang Wang and Deyu Fu and Hao Wu and others},
  title = {{SOAP, Muon, and Beyond: Pushing LLM Pretraining Scales}},
  year = {2026},
  howpublished = {\href{https://arxiv.org/abs/2607.20548}{arXiv:2607.20548}}
}

@misc{kimi2026,
  author = {{Kimi Team}},
  title = {{Kimi K3: Open Frontier Intelligence}},
  year = {2026},
  howpublished = {\href{https://arxiv.org/abs/2607.24653}{arXiv:2607.24653}}
}

@misc{deepseek2026,
  author = {{DeepSeek-AI}},
  title = {{DeepSeek-V4: Towards Highly Efficient Million-Token Context Intelligence}},
  year = {2026},
  howpublished = {\href{https://arxiv.org/abs/2606.19348}{arXiv:2606.19348}}
}

@misc{desjardins2015,
  author = {Guillaume Desjardins and Karen Simonyan and Razvan Pascanu and Koray Kavukcuoglu},
  title = {{Natural Neural Networks}},
  year = {2015},
  howpublished = {NeurIPS. \href{https://arxiv.org/abs/1507.00210}{arXiv:1507.00210}}
}

@incollection{lecun1998,
  author = {Yann LeCun and L{\'e}on Bottou and Genevieve B. Orr and Klaus-Robert M{\"u}ller},
  title = {{Efficient BackProp}},
  booktitle = {Neural Networks: Tricks of the Trade},
  publisher = {Springer},
  pages = {9--50},
  year = {1998},
  note = {\href{https://doi.org/10.1007/3-540-49430-8_2}{doi:10.1007/3-540-49430-8\_2}}
}

@misc{pethick2025,
  author = {Thomas Pethick and Wanyun Xie and Kimon Antonakopoulos and Zhenyu Zhu and Antonio Silveti-Falls and Volkan Cevher},
  title = {{Training Deep Learning Models with Norm-Constrained LMOs}},
  year = {2025},
  howpublished = {\href{https://arxiv.org/abs/2502.07529}{arXiv:2502.07529}}
}

@misc{an2025,
  author = {Kang An and Yuxing Liu and Rui Pan and Yi Ren and Shiqian Ma and Donald Goldfarb and Tong Zhang},
  title = {{ASGO: Adaptive Structured Gradient Optimization}},
  year = {2025},
  howpublished = {\href{https://arxiv.org/abs/2503.20762}{arXiv:2503.20762}}
}

@misc{xie2025,
  author = {Shuo Xie and Tianhao Wang and Sashank J. Reddi and Sanjiv Kumar and Zhiyuan Li},
  title = {{Structured Preconditioners in Adaptive Optimization: A Unified Analysis}},
  year = {2025},
  howpublished = {\href{https://proceedings.mlr.press/v267/xie25j.html}{ICML}. \href{https://arxiv.org/abs/2503.10537}{arXiv:2503.10537}}
}

@misc{veprikov2025,
  author = {Andrey Veprikov and Arman Bolatov and Samuel Horváth and Aleksandr Beznosikov and Martin Takáč and Slavomir Hanzely},
  title = {{Preconditioned Norms: A Unified Framework for Steepest Descent, Quasi-Newton and Adaptive Methods}},
  year = {2025},
  howpublished = {\href{https://arxiv.org/abs/2510.10777v1}{arXiv:2510.10777v1}}
}

@misc{xu2026,
  author = {Chenrui Xu and Wenjing Yan and Ying-Jun Angela Zhang},
  title = {{FISMO: Fisher-Structured Momentum-Orthogonalized Optimizer}},
  year = {2026},
  howpublished = {\href{https://arxiv.org/abs/2601.21750}{arXiv:2601.21750}}
}

@misc{liu2026muon2,
  author = {Ziyue Liu and Ruijie Zhang and Zhengyang Wang and Yequan Zhao and Yupeng Su and Zi Yang and Zheng Zhang},
  title = {{Muon$^2$: Boosting Muon via Adaptive Second-Moment Preconditioning}},
  year = {2026},
  howpublished = {\href{https://arxiv.org/abs/2604.09967}{arXiv:2604.09967}}
}

@misc{chang2026,
  author = {Da Chang and Qiankun Shi and Lvgang Zhang and Yu Li and Ruijie Zhang and Yao Lu and Yongxiang Liu and Ganzhao Yuan},
  title = {{MuonEq: Balancing Before Orthogonalization with Lightweight Equilibration}},
  year = {2026},
  howpublished = {\href{https://arxiv.org/abs/2603.28254}{arXiv:2603.28254}}
}

@misc{si2025,
  author = {Chongjie Si and Debing Zhang and Wei Shen},
  title = {{AdaMuon: Adaptive Muon Optimizer}},
  year = {2025},
  howpublished = {\href{https://arxiv.org/abs/2507.11005}{arXiv:2507.11005}}
}

@misc{wu2026malt,
  author = {Tongle Wu and Huanyu Dong and Ying Sun and Ziye Ma},
  title = {{MALT: Lightweight Curvature-Aware Muon via Diagonal Preconditioning}},
  year = {2026},
  howpublished = {\href{https://arxiv.org/abs/2608.05088}{arXiv:2608.05088}}
}

@inproceedings{benzing2022,
  author = {Frederik Benzing},
  title = {{Gradient Descent on Neurons and its Link to Approximate Second-order Optimization}},
  booktitle = {Proceedings of the 39th International Conference on Machine Learning},
  pages = {1817--1853},
  year = {2022},
  note = {\href{https://proceedings.mlr.press/v162/benzing22a.html}{PMLR 162}}
}

@inproceedings{li2026normuon,
  author = {Zichong Li and Liming Liu and Chen Liang and Weizhu Chen and Tuo Zhao},
  title = {{NorMuon: Making Muon more efficient and scalable}},
  booktitle = {Proceedings of the 43rd International Conference on Machine Learning},
  pages = {68514--68533},
  year = {2026},
  note = {\href{https://proceedings.mlr.press/v306/li26dh.html}{PMLR 306}}
}

@misc{qiu2025gated,
  author = {Zihan Qiu and Zekun Wang and Bo Zheng and Zeyu Huang and Kaiyue Wen and others},
  title = {{Gated Attention for Large Language Models: Non-linearity, Sparsity, and Attention-Sink-Free}},
  year = {2025},
  howpublished = {\href{https://arxiv.org/abs/2505.06708}{arXiv:2505.06708}}
}

@misc{qiu2026norm,
  author = {Zihan Qiu and Zeyu Huang and Kaiyue Wen and Peng Jin and Bo Zheng and others},
  title = {{A Unified View of Attention and Residual Sinks: Outlier-Driven Rescaling is Essential for Transformer Training}},
  year = {2026},
  howpublished = {\href{https://arxiv.org/abs/2601.22966}{arXiv:2601.22966}}
}

@article{amari1998,
  author = {Amari, Shun-ichi},
  title = {{Natural Gradient Works Efficiently in Learning}},
  journal = {Neural Computation},
  volume = {10},
  number = {2},
  pages = {251--276},
  year = {1998}
}

@misc{amsel2026,
  author = {Noah Amsel and David Persson and Christopher Musco and Robert M. Gower},
  title = {{The Polar Express: Optimal Matrix Sign Methods and Their Application to the Muon Algorithm}},
  year = {2026},
  howpublished = {ICLR. \href{https://arxiv.org/abs/2505.16932}{arXiv:2505.16932}}
}

@misc{anil2020,
  author = {Rohan Anil and Vineet Gupta and Tomer Koren and Kevin Regan and Yoram Singer},
  title = {{Scalable Second Order Optimization for Deep Learning}},
  year = {2020},
  howpublished = {\href{https://arxiv.org/abs/2002.09018}{arXiv:2002.09018}}
}

@misc{azerbayev2024,
  author = {Zhangir Azerbayev and Hailey Schoelkopf and Keiran Paster and Dos Santos, Marco and Stephen McAleer and others},
  title = {{Llemma: An Open Language Model for Mathematics}},
  year = {2024},
  howpublished = {ICLR. \href{https://arxiv.org/abs/2310.10631}{arXiv:2310.10631}}
}

@inproceedings{carlson2015ssd,
  author = {David Carlson and Volkan Cevher and Lawrence Carin},
  title = {{Stochastic Spectral Descent for Restricted Boltzmann Machines}},
  booktitle = {Proceedings of the 18th International Conference on Artificial Intelligence and Statistics},
  pages = {111--119},
  year = {2015},
  note = {\href{https://proceedings.mlr.press/v38/carlson15.html}{PMLR 38}}
}

@inproceedings{carlson2015,
  author = {David E. Carlson and Edo Collins and Ya-Ping Hsieh and Lawrence Carin and Volkan Cevher},
  title = {{Preconditioned Spectral Descent for Deep Learning}},
  booktitle = {Advances in Neural Information Processing Systems},
  volume = {28},
  year = {2015}
}

@misc{chen2025spectral,
  author = {Lizhang Chen and Jonathan Li and Qiang Liu},
  title = {{Muon Optimizes Under Spectral Norm Constraints}},
  year = {2025},
  howpublished = {\href{https://arxiv.org/abs/2506.15054}{arXiv:2506.15054}}
}

@misc{dettmers2022,
  author = {Tim Dettmers and Mike Lewis and Younes Belkada and Luke Zettlemoyer},
  title = {{LLM.int8(): 8-bit Matrix Multiplication for Transformers at Scale}},
  year = {2022},
  howpublished = {NeurIPS. \href{https://arxiv.org/abs/2208.07339}{arXiv:2208.07339}}
}

@article{duchi2011,
  author = {John Duchi and Elad Hazan and Yoram Singer},
  title = {{Adaptive Subgradient Methods for Online Learning and Stochastic Optimization}},
  journal = {Journal of Machine Learning Research},
  volume = {12},
  pages = {2121--2159},
  year = {2011}
}

@misc{eschenhagen2023,
  author = {Runa Eschenhagen and Alexander Immer and Richard E. Turner and Frank Schneider and Philipp Hennig},
  title = {{Kronecker-Factored Approximate Curvature for Modern Neural Network Architectures}},
  year = {2023},
  howpublished = {NeurIPS. \href{https://arxiv.org/abs/2311.00636}{arXiv:2311.00636}}
}

@misc{eschenhagen2025,
  author = {Runa Eschenhagen and Aaron Defazio and Tsung-Hsien Lee and Richard E. Turner and Hao-Jun Michael Shi},
  title = {{Purifying Shampoo: Investigating Shampoo's Heuristics by Decomposing its Preconditioner}},
  year = {2025},
  howpublished = {NeurIPS. \href{https://arxiv.org/abs/2506.03595}{arXiv:2506.03595}}
}

@misc{ethayarajh2019,
  author = {Kawin Ethayarajh},
  title = {{How Contextual are Contextualized Word Representations? Comparing the Geometry of BERT, ELMo, and GPT-2 Embeddings}},
  year = {2019},
  howpublished = {EMNLP. \href{https://arxiv.org/abs/1909.00512}{arXiv:1909.00512}}
}

@misc{george2018,
  author = {Thomas George and C{\'e}sar Laurent and Xavier Bouthillier and Nicolas Ballas and Pascal Vincent},
  title = {{Fast Approximate Natural Gradient Descent in a Kronecker-factored Eigenbasis}},
  year = {2018},
  howpublished = {NeurIPS. \href{https://arxiv.org/abs/1806.03884}{arXiv:1806.03884}}
}

@book{higham2008,
  author = {Nicholas J. Higham},
  title = {{Functions of Matrices: Theory and Computation}},
  publisher = {SIAM},
  year = {2008}
}

@misc{hoffmann2022,
  author = {Jordan Hoffmann and Sebastian Borgeaud and Arthur Mensch and Elena Buchatskaya and Trevor Cai and others},
  title = {{Training Compute-Optimal Large Language Models}},
  year = {2022},
  howpublished = {NeurIPS. \href{https://arxiv.org/abs/2203.15556}{arXiv:2203.15556}}
}

@misc{kaplan2020,
  author = {Jared Kaplan and Sam McCandlish and Tom Henighan and Tom B. Brown and Benjamin Chess and others},
  title = {{Scaling Laws for Neural Language Models}},
  year = {2020},
  howpublished = {\href{https://arxiv.org/abs/2001.08361}{arXiv:2001.08361}}
}

@misc{kimi2025,
  author = {{Kimi Team}},
  title = {{Kimi K2: Open Agentic Intelligence}},
  year = {2025},
  howpublished = {\href{https://arxiv.org/abs/2507.20534}{arXiv:2507.20534}}
}

@misc{kunstner2019,
  author = {Frederik Kunstner and Lukas Balles and Philipp Hennig},
  title = {{Limitations of the Empirical Fisher Approximation for Natural Gradient Descent}},
  year = {2019},
  howpublished = {NeurIPS. \href{https://arxiv.org/abs/1905.12558}{arXiv:1905.12558}}
}

@misc{li2023starcoder,
  author = {Raymond Li and Ben Allal, Loubna and Yangtian Zi and Niklas Muennighoff and Denis Kocetkov and others},
  title = {{StarCoder: May the Source Be with You!}},
  year = {2023},
  howpublished = {\href{https://arxiv.org/abs/2305.06161}{arXiv:2305.06161}}
}

@misc{parshakova2026,
  author = {Tetiana Parshakova and Robert M. Gower and Paulo Orenstein},
  title = {{Stochastic Optimization Methods through Statistical Whitening}},
  year = {2026},
  howpublished = {\href{https://arxiv.org/abs/2610.24839}{arXiv:2610.24839}}
}

@article{pearlmutter1994,
  author = {Barak A. Pearlmutter},
  title = {{Fast Exact Multiplication by the Hessian}},
  journal = {Neural Computation},
  volume = {6},
  number = {1},
  pages = {147--160},
  year = {1994}
}

@misc{raffel2020,
  author = {Colin Raffel and Noam Shazeer and Adam Roberts and Katherine Lee and Sharan Narang and others},
  title = {{Exploring the Limits of Transfer Learning with a Unified Text-to-Text Transformer}},
  year = {2020},
  howpublished = {JMLR. \href{https://arxiv.org/abs/1910.10683}{arXiv:1910.10683}}
}

@misc{shallue2019,
  author = {Christopher J. Shallue and Jaehoon Lee and Joseph Antognini and Jascha Sohl-Dickstein and Roy Frostig and George E. Dahl},
  title = {{Measuring the Effects of Data Parallelism on Neural Network Training}},
  year = {2019},
  howpublished = {JMLR. \href{https://arxiv.org/abs/1811.03600}{arXiv:1811.03600}}
}

@misc{sun2024,
  author = {Mingjie Sun and Xinlei Chen and J. Zico Kolter and Zhuang Liu},
  title = {{Massive Activations in Large Language Models}},
  year = {2024},
  howpublished = {COLM. \href{https://arxiv.org/abs/2402.17762}{arXiv:2402.17762}}
}

@misc{zhang2025concurrence,
  author = {Thomas T. Zhang and Behrad Moniri and Ansh Nagwekar and Faraz Rahman and Anton Xue and Hamed Hassani and Nikolai Matni},
  title = {{On the Concurrence of Layer-wise Preconditioning Methods and Provable Feature Learning}},
  year = {2025},
  howpublished = {ICML. \href{https://arxiv.org/abs/2502.01763}{arXiv:2502.01763}}
}

@misc{zhang2026dopr,
  author = {Thomas T. Zhang and Alok Shah and Yifei Zhang and Vincent Zhang and Nikolai Matni and Max Simchowitz},
  title = {{Double Preconditioning (DoPr): Optimization for Test-Time Performance, not Validation Loss}},
  year = {2026},
  howpublished = {\href{https://arxiv.org/abs/2606.06418}{arXiv:2606.06418}}
}

@misc{liu2023same,
  author = {Hong Liu and Sang Michael Xie and Zhiyuan Li and Tengyu Ma},
  title = {{Same Pre-training Loss, Better Downstream: Implicit Bias Matters for Language Models}},
  year = {2023},
  howpublished = {ICML. \href{https://arxiv.org/abs/2210.14199}{arXiv:2210.14199}}
}

@misc{wen2025wsd,
  author = {Kaiyue Wen and Zhiyuan Li and Jason Wang and David Hall and Percy Liang and Tengyu Ma},
  title = {{Understanding Warmup-Stable-Decay Learning Rates: A River Valley Loss Landscape Perspective}},
  year = {2025},
  howpublished = {ICLR. \href{https://arxiv.org/abs/2410.05192}{arXiv:2410.05192}}
}

@misc{xie2024implicit,
  author = {Shuo Xie and Zhiyuan Li},
  title = {{Implicit Bias of AdamW: $\ell_\infty$-Norm Constrained Optimization}},
  year = {2024},
  howpublished = {\href{https://proceedings.mlr.press/v235/xie24e.html}{ICML}. \href{https://arxiv.org/abs/2404.04454}{arXiv:2404.04454}}
}

@misc{xie2025linf,
  author = {Shuo Xie and Mohamad Amin Mohamadi and Zhiyuan Li},
  title = {{Adam Exploits $\ell_\infty$-geometry of Loss Landscape via Coordinate-wise Adaptivity}},
  year = {2025},
  howpublished = {ICLR. \href{https://arxiv.org/abs/2410.08198}{arXiv:2410.08198}}
}

@misc{goel2026hera,
  author = {Gautam Goel and Mahdi Soltanolkotabi and Peter Bartlett},
  title = {{Training Dynamics of Softmax Self-Attention: Fast Global Convergence via Preconditioning}},
  year = {2026},
  howpublished = {\href{https://arxiv.org/abs/2603.01514}{arXiv:2603.01514}}
}

@misc{davis2025spectral,
  author = {Damek Davis and Dmitriy Drusvyatskiy},
  title = {{When do spectral gradient updates help in deep learning?}},
  year = {2025},
  howpublished = {\href{https://arxiv.org/abs/2512.04299}{arXiv:2512.04299}}
}
\clearpage
\appendix
\setlength{\intextsep}{8pt plus 1pt minus 1pt}
\setlength{\parskip}{2pt plus .5pt minus .25pt}
\section*{Appendix}
\begingroup\small
\noindent\begin{tabular*}{\linewidth}{@{\extracolsep{\fill}}lr@{\hskip 2em}lr@{}}
\hyperref[app:algorithms]{A\quad Additional method details} & \pageref{app:algorithms} &
\hyperref[app:results]{D\quad Additional experimental results} & \pageref{app:results}\\
\hyperref[app:scaling]{B\quad Experimental setup} & \pageref{app:scaling} &
\hyperref[app:geometry-studies]{E\quad Further analysis of input geometry} & \pageref{app:geometry-studies}\\
\hyperref[app:efficiency]{C\quad Estimating token savings} & \pageref{app:efficiency} &
\hyperref[app:additional-histories]{F\quad Learning curves} & \pageref{app:additional-histories}
\end{tabular*}
\endgroup

\section{Additional Method Details}\label{app:algorithms}
\subsection{Update geometry}\label{app:geometry}

\paragraph{Alignment at a fixed outer exponent.}
Let $\mathbf{C}\succ\mathbf{0}$ and $a,b\geq0$. Following Section~\ref{sec:split}, write $\mathbf{O}_a=\polar(\mathbf{M}\mathbf{R}_a)$ and $\mathbf{D}_{a,b}=\mathbf{O}_a\mathbf{R}_b$, where $\mathbf{R}_\alpha\propto \mathbf{C}^{-\alpha}$ and $\mathbf{R}_0=\mathbf{I}_{d_{\mathrm{in}}}$. For any momentum matrix $\mathbf{M}$, the singular values of $\mathbf{O}_a$ are either zero or one, so $\|\mathbf{D}_{a,b}\mathbf{R}_b^{-1}\|_{\mathrm{op}}=\|\mathbf{O}_a\|_{\mathrm{op}}\leq1$. By Section~\ref{sec:split} with $\mathbf{R}=\mathbf{R}_b$, the equal-exponent update $\mathbf{D}_{b,b}$ maximizes $\langle \mathbf{M},\mathbf{D}\rangle$ under this constraint. Hence
\[
\langle \mathbf{M},\mathbf{D}_{b,b}\rangle \geq \langle \mathbf{M},\mathbf{D}_{a,b}\rangle.
\]
This inequality compares alignment with the same momentum matrix at a single step under exact orthogonalization. In our modded-nanoGPT experiments, we obtain lower final FineWeb validation loss with $(1/2,1/8)$ than with $(1/8,1/8)$ at all 12 tested combinations of batch size and learning rate (Figure~\ref{fig:strengths-all}).

\paragraph{Wide matrices.}
When $d_{\mathrm{out}}<d_{\mathrm{in}}$, the inner exponent can also affect the length of $\mathbf{D}_{a,b}\mathbf{q}_i$. Write $\mathbf{M}\mathbf{R}_a=\mathbf{U}\boldsymbol{\Sigma} \mathbf{V}^\top$, retaining only the nonzero singular values as in Section~\ref{sec:background}. Then $\mathbf{O}_a=\mathbf{U}\mathbf{V}^\top$, so $\boldsymbol{\Pi}_a=\mathbf{O}_a^\top \mathbf{O}_a=\mathbf{V}\mathbf{V}^\top$ is the orthogonal projector onto the row space of $\mathbf{M}\mathbf{R}_a$. Since $\mathbf{R}_b \mathbf{q}_i=r_{b,i}\mathbf{q}_i$,
\[
\|\mathbf{D}_{a,b}\mathbf{q}_i\|_2^2
=r_{b,i}^{\,2}\,\mathbf{q}_i^\top\boldsymbol{\Pi}_a \mathbf{q}_i.
\]
For example, let $\mathbf{M}=\begin{pmatrix}1&1\end{pmatrix}$, $\mathbf{C}=\operatorname{diag}(4,1)$, and $b=0$. The row space of $\mathbf{M}\mathbf{R}_a$ is spanned by $(4^{-a},1)^\top$, so
\[
\|\mathbf{D}_{a,0}\mathbf{q}_1\|_2^2=\frac{4^{-2a}}{1+4^{-2a}}.
\]
Increasing $a$ from $0$ to $1/2$ reduces this squared length from $1/2$ to $1/5$.

\subsection{Computational and memory efficiency}\label{app:runtime}

Section~\ref{sec:overhead} gives the cost for one weight matrix. To extend this calculation to the full model, we separate the cost of computing the factors from that of applying them (see also \citet[Section~7.3]{vyas2024}). Let $h$ index distinct inputs with $k_h$ sampled rows of width $d_h$ across all devices per update. Write $\mathbf{W}_j\in\mathbb{R}^{d_{j,\mathrm{out}}\times d_{j,\mathrm{in}}}$ for the $j$th hidden weight matrix. We count arithmetic operations across all devices. With a bounded number of refinement iterations, MuonT's additional work per update over Muon is
\[
O\Biggl(
  \underbrace{\sum_h k_h d_h^2}_{\text{input Gram matrices}}
  + \underbrace{\sum_h d_h^3}_{\text{factor computation}}
  + \underbrace{\sum_j d_{j,\mathrm{out}}d_{j,\mathrm{in}}^2}_{\text{factor application}}
\Biggr).
\]
Projections sharing inputs share the first two costs. Both optimizers use the same number of Newton--Schulz iterations.

\paragraph{Applying the factors.}
The reference implementation computes all three factors from one eigendecomposition. For each weight matrix, we form $\mathbf{M}_t \mathbf{H}_{a,t}$, multiply the Newton--Schulz output $\mathbf{O}_t=\mathrm{NS}(\mathbf{M}_t\mathbf{H}_{a,t})$ by $\mathbf{R}_{b,t}$, and multiply $\mathbf{W}_t$ by $\mathbf{R}_{b,t}^2$. The fast implementation uses
\[
s \mathbf{O}_t \mathbf{R}_{b,t}+\lambda \mathbf{W}_t \mathbf{R}_{b,t}^2
=\bigl(s \mathbf{O}_t+\lambda \mathbf{W}_t \mathbf{R}_{b,t}\bigr)\mathbf{R}_{b,t}.
\]
Both implementations use three matrix products per weight matrix to apply the factors. Factoring out $\mathbf{R}_{b,t}$ avoids materializing $\mathbf{R}_{b,t}^2$. AdamT (Algorithm~\ref{alg:adamt}) uses four products (gradient, first moment, adaptive step, and decay), or five if we apply $\mathbf{R}_t$ twice to $\mathbf{W}_t$ as in the fast implementation. Mixed precision may require multiple GPU operations per product.

\paragraph{Input statistics and matrix powers.}
As in Section~\ref{sec:implementation}, we start from $\mathbf{C}_0=\mathbf{0}$ and update $\mathbf{C}_t=\rho \mathbf{C}_{t-1}+(1-\rho)\mathbf{X}_t^\top \mathbf{X}_t/k_t$. When $\tr(\mathbf{C}_t)>0$, dividing $\mathbf{C}_t$ by $1-\rho^t$ leaves $d_{\mathrm{in}}\mathbf{C}_t/\tr(\mathbf{C}_t)$ unchanged, so Algorithms~\ref{alg:muont} and~\ref{alg:adamt} omit this bias correction. In the timed MuonT run, we compute fresh eigendecompositions for the first 20 steps, then refine the current matrix powers in a cached eigenbasis. We stagger CPU refreshes across inputs on a four-step schedule and use the new bases as they become available. If the estimated error exceeds the tolerance, we run extra iterations and fall back to a fresh GPU eigendecomposition if necessary. Table~\ref{tab:gated-robust} compares fast and exact matrix powers for MuonT $(1/4,1/4)$ on Marin 130M.

\paragraph{Memory and distributed execution.}
We shard the input statistics and their factors or cached bases across GPUs. This state requires $O(\sum_h d_h^2)$ storage in total. Each GPU also stores the packed upper triangles of the partial Gram matrices for all inputs. Temporary workspaces and sampled inputs contribute to peak memory.

In Marin, seven hidden weight matrices in each block share four distinct inputs. The query, key, and value projections share one input, and the MLP gate and up projections share another. The attention output projection has its own input. All three inputs have the model width $d_{\mathrm{model}}$. The MLP down projection takes an input of width $4d_{\mathrm{model}}$, so it accounts for $16/19$ of $\sum_h d_h^2$ and $64/67$ of $\sum_h d_h^3$ within the block. Its runtime share also depends on kernel throughput.

In the timed Marin 1.2B run at 4M tokens per update, each GPU processes 32 microbatches of four sequences. We sample 286 of 4,096 positions per sequence (Appendix~\ref{app:opt}). Across 32 blocks with $d_{\mathrm{model}}=1{,}536$, buffering two microbatches requires $2\times4\times286\times32\times7d_{\mathrm{model}}$ BF16 elements (1.47\,GiB per GPU), versus 23.46\,GiB for all 32. These sizes cover only the sampled rows. A reduce-scatter sums the partial Gram matrices and routes each sum to the GPU responsible for that layer. A separate CUDA stream can overlap factor computation with the last microbatch's backward pass. Each GPU computes its assigned updates before an all-gather distributes them.

\paragraph{Timing comparison.}
We timed one run per optimizer at the same token budget and a batch size of 4M tokens (Table~\ref{tab:cost}). We set the peak learning rate for hidden weight matrices to 0.022627 for Muon and 0.032 for MuonT (a $\sqrt{2}$ multiplier). Both runs used $\lambda=0.1$. We computed median step time and throughput over 566 ten-step windows per run after the first 100 updates. For the estimated 13.0\% token saving in Table~\ref{tab:large}, we used the lower-loss Muon control with a peak learning rate of 0.016 and $\lambda=0.141421$ (Appendix~\ref{app:opt}, Table~\ref{tab:muon-hp}). The 8M runs use different GPU models, so we report timing only at 4M.
\FloatBarrier

\clearpage
\subsection{Applying Toner to AdamW}\label{sec:adamt}

With a fixed input factor $\mathbf{H}$, averaging gradients and then multiplying by $\mathbf{H}$ gives the same first moment as averaging transformed gradients. Elementwise squaring can introduce cross terms in $(\mathbf{G}_t\mathbf{H})^{\odot 2}$ that are absent from $\mathbf{G}_t^{\odot 2}$. As $\mathbf{H}_t$ changes, we keep the first moment in the original coordinates and accumulate the second from $(\mathbf{G}_t \mathbf{H}_t)^{\odot 2}$. Using $\mathbf{R}_t$ instead would scale each squared gradient by $d_{\mathrm{in}}/\|\mathbf{H}_t\|_F^2$ (Eq.~\eqref{eq:toner-factors}). We apply $\mathbf{H}_t$ to $\widehat{\mathbf{m}}_t$ and rescale $\mathbf{U}_t\mathbf{R}_t$ to match the Frobenius norm of $\mathbf{U}_t$ (Algorithm~\ref{alg:adamt}).

\begin{algorithm}[!ht]
\caption{AdamT with equal exponents $(1/4,1/4)$}\label{alg:adamt}
\begin{algorithmic}[1]
\Require Weights $\mathbf{W}_t\in\mathbb{R}^{d_{\mathrm{out}}\times d_{\mathrm{in}}}$, gradient $\mathbf{G}_t$, sampled inputs $\mathbf{X}_t\in\mathbb{R}^{k_t\times d_{\mathrm{in}}}$
\Require State $(\mathbf{C}_{t-1},\mathbf{m}_{t-1},\mathbf{v}_{t-1})$ (initially zero), hyperparameters $(\eta_t,\lambda,\beta_1,\beta_2,\rho,\epsilon,\epsilon_{\mathrm{Adam}})$
\State $\mathbf{C}_t \gets \rho \mathbf{C}_{t-1}+(1-\rho)\mathbf{X}_t^\top \mathbf{X}_t/k_t$
\State Form $\mathbf{H}_t=\mathbf{H}_{1/4,t}$ and $\mathbf{R}_t=\mathbf{R}_{1/4,t}$ by Eq.~\eqref{eq:toner-factors}.
\State $\mathbf{m}_t \gets \beta_1 \mathbf{m}_{t-1}+(1-\beta_1)\mathbf{G}_t$
\State $\mathbf{v}_t \gets \beta_2 \mathbf{v}_{t-1}+(1-\beta_2)(\mathbf{G}_t\mathbf{H}_t)^{\odot 2}$
\State $\widehat{\mathbf{m}}_t \gets \mathbf{m}_t/(1-\beta_1^t), \qquad \widehat{\mathbf{v}}_t \gets \mathbf{v}_t/(1-\beta_2^t)$
\State $\mathbf{U}_t \gets \dfrac{\widehat{\mathbf{m}}_t \mathbf{H}_t}{\sqrt{\widehat{\mathbf{v}}_t}+\epsilon_{\mathrm{Adam}}}$ \Comment{elementwise division and square root}
\If{$\mathbf{U}_t=\mathbf{0}$}
  \State $\mathbf{D}_t \gets \mathbf{0}$
\Else
  \State $\mathbf{D}_t \gets (\mathbf{U}_t\mathbf{R}_t)\,\|\mathbf{U}_t\|_F/\|\mathbf{U}_t\mathbf{R}_t\|_F$
\EndIf
\State $\mathbf{W}_{t+1} \gets \mathbf{W}_t-\eta_t\bigl(\mathbf{D}_t+\lambda \mathbf{W}_t\mathbf{R}_t^2\bigr)$
\State \Return $\mathbf{W}_{t+1}$ and state $(\mathbf{C}_t,\mathbf{m}_t,\mathbf{v}_t)$
\end{algorithmic}
\end{algorithm}

\begin{figure}[!htbp]
\centering\includegraphics[width=\paperfigwidth]{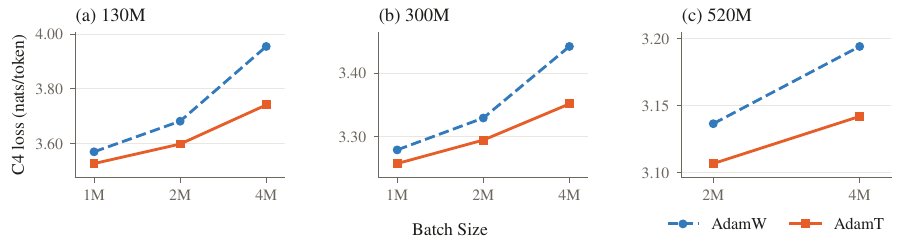}
\caption{\textbf{AdamT and AdamW on Marin.} Final C4 validation loss in nats per token at the base budgets in Table~\ref{tab:models}. AdamT uses equal exponents $(1/4,1/4)$. Vertical scales vary by model.}
\label{fig:adam}
\end{figure}

\begin{figure}[H]
\centering\includegraphics[width=\paperfigwidth]{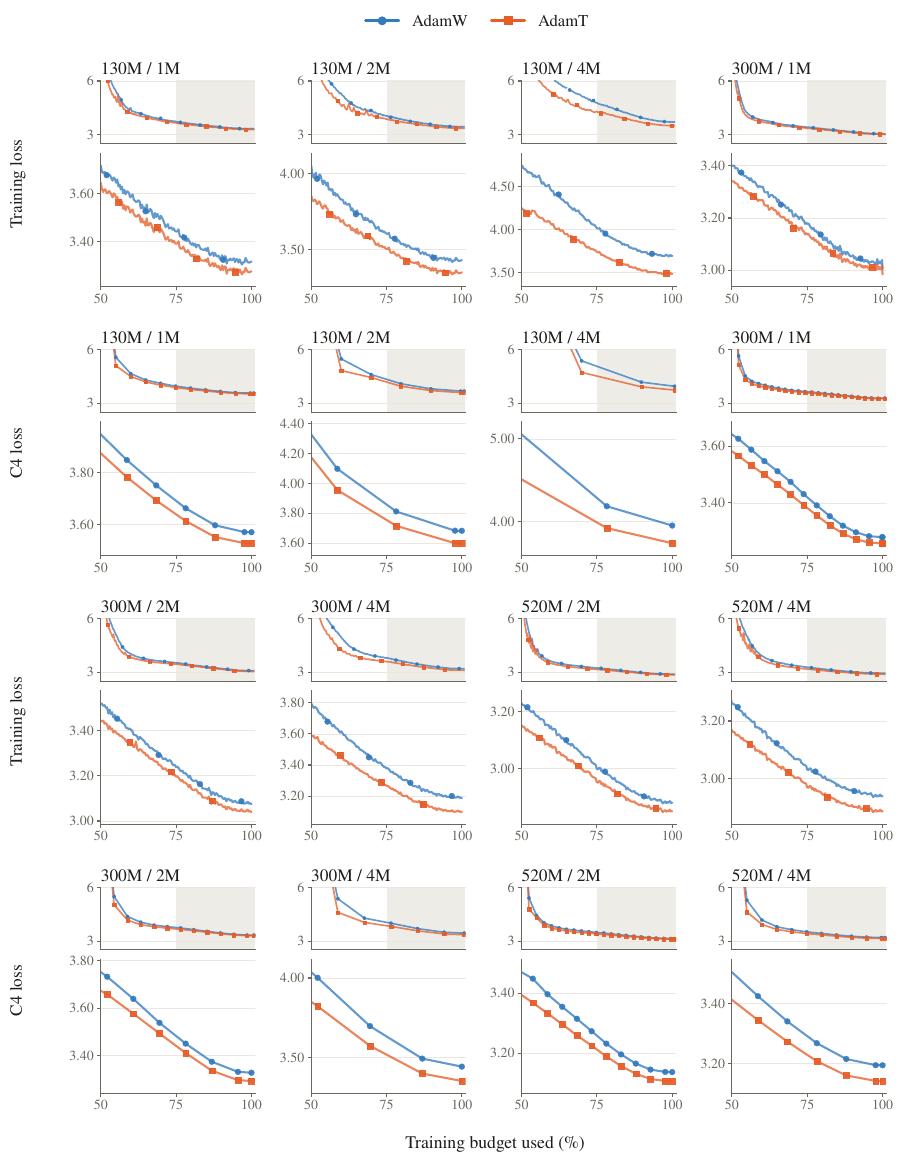}
\caption{\textbf{AdamW and AdamT at the base budgets.} Each model and batch size has paired training and C4 validation curves. Three consecutive training windows are missing from the 130M AdamW run at batch 4M.}
\label{fig:hist-adam}
\end{figure}

\paragraph{Pretraining results.}
On Marin, we tune AdamW first, multiply the hidden-matrix learning rate by $\sqrt{2}$ for AdamT, and keep the scalar weight decay coefficient fixed (Table~\ref{tab:adam-hp}). We fix both exponents at $1/4$ without a separate sweep and obtain lower final C4 validation loss with AdamT than with AdamW in all eight Marin comparisons (Figures~\ref{fig:adam} and~\ref{fig:hist-adam}). At 2M tokens per update, we estimate token savings of 23.7\% at 130M and 15.3\% at 300M. For each model, we fit the AdamW loss curve at the base and double token budgets using the $L_\infty$ estimate for Muon (Appendix~\ref{app:efficiency}, Table~\ref{tab:estimators}). On modded-nanoGPT, AdamT improves on AdamW at all four batch sizes. Figure~\ref{fig:fineweb}(a) reports the mean FineWeb validation loss over one or two AdamT runs at each selected setting.

\FloatBarrier

\clearpage
\section{Experimental Setup}\label{app:scaling}
\subsection{Marin pretraining}
We train 32-block Llama-style models with 4,096-token sequences. Our PyTorch runs mix DCLM \citep{dclm}, StarCoderData \citep{li2023starcoder}, and Proof-Pile-2 \citep{azerbayev2024} tokenized with the Llama 3.1 tokenizer. We evaluate on English C4 from Paloma \citep{paloma}.

\begin{table}[H]
\renewcommand{\arraystretch}{1.02}
\centering\small
\begin{tabular*}{.96\linewidth}{@{\extracolsep{\fill}}lrrrrr@{}}
\toprule
Model & Total parameters & Width & Heads & MLP width & Tokens\\
\midrule
130M & 266M & 512 & 8 & 2,048 & 2.68B\\
300M & 499M & 768 & 12 & 3,072 & 6.04B\\
520M & 800M & 1,024 & 16 & 4,096 & 10.74B\\
1.2B & 1.60B & 1,536 & 24 & 6,144 & 24.16B\\
\bottomrule
\end{tabular*}
\caption{\textbf{Marin models and training budgets.} Totals include the input and output embeddings.}
\label{tab:models}
\end{table}

\subsection{Optimization and hyperparameter selection}\label{app:opt}
We transfer Marin's settings across batch sizes following \citet{dang2026}. For 130M--520M we refine the baselines one hyperparameter at a time in factors of $\sqrt{2}$, accepting changes that lower training loss and improve validation loss by more than 0.003 nats per token. The \href{https://github.com/mohamad-amin/Toner/tree/90a2a6775c89aee0ccd71b8cc446788fab6853ac/reproduce/marin}{run configurations} give exact settings.

\begin{table}[H]
\renewcommand{\arraystretch}{1.02}
\centering\small
\setlength{\tabcolsep}{3pt}
\begin{tabular*}{\linewidth}{@{\extracolsep{\fill}}llrrrrrrr@{}}
\toprule
& &\multicolumn{2}{c}{Matrix LR} &\multicolumn{2}{c}{Weight decay} & &\multicolumn{2}{c}{Auxiliary AdamW}\\
\cmidrule(lr){3-4}\cmidrule(lr){5-6}\cmidrule(l){8-9}
Model & Batch & Muon & MuonT & Muon & MuonT & $\mu$ & LR & $\beta_2$\\
\midrule
130M & 0.5M & 0.016 & 0.022627 & 0.1 & 0.1 & 0.95 & 0.0048 & 0.98\\
 & 1M & 0.016 & 0.022627 & 0.2 & 0.2 & 0.95 & 0.006788 & 0.9604\\
 & 2M & 0.032 & 0.045255 & 0.141421 & 0.141421 & 0.95 & 0.0096 & 0.922368\\
 & 4M & 0.045255 & 0.064 & 0.141421 & 0.141421 & 0.95 & 0.0096 & 0.850763\\
\addlinespace[3pt]
300M & 0.5M & 0.008 & 0.011314 & 0.1 & 0.1 & 0.98 & 0.0032 & 0.98\\
 & 1M & 0.011314 & 0.016 & 0.141421 & 0.141421 & 0.95 & 0.0032 & 0.9604\\
 & 2M & 0.016 & 0.022627 & 0.2 & 0.2 & 0.95 & 0.0032 & 0.922368\\
 & 4M & 0.032 & 0.045255 & 0.141421 & 0.141421 & 0.95 & 0.004525 & 0.850763\\
\addlinespace[3pt]
520M & 0.5M & 0.008 & 0.011314 & 0.1 & 0.1 & 0.98 & 0.0024 & 0.98\\
 & 1M & 0.016 & 0.022627 & 0.1 & 0.1 & 0.95 & 0.0024 & 0.9604\\
 & 2M & 0.016 & 0.022627 & 0.141421 & 0.141421 & 0.95 & 0.0024 & 0.922368\\
 & 4M & 0.032 & 0.045255 & 0.1 & 0.1 & 0.95 & 0.0024 & 0.850763\\
\addlinespace[3pt]
1.2B & 1M & 0.008 & 0.011314 & 0.1 & 0.1 & 0.98 & 0.0024 & 0.98\\
 & 2M & 0.008 & 0.011314 & 0.2 & 0.2 & 0.95 & 0.0024 & 0.9604\\
 & 4M & 0.016 & 0.032 & 0.141421 & 0.1 & 0.95 & 0.0024 & 0.850763\\
 & 8M & 0.022627 & 0.032 & 0.2 & 0.2 & 0.95 & 0.0024 & 0.723798\\
\bottomrule
\end{tabular*}
\caption{\textbf{Base-budget settings.} Peak rates and hidden-matrix decay coefficients rounded to six decimals. Momentum $\mu$ and auxiliary AdamW settings ($\beta_1=0.8$) are shared within each pair.}
\label{tab:muon-hp}
\end{table}

Muon and MuonT use Nesterov momentum and ten Newton--Schulz iterations. The 130M and 300M learning rates stay constant for the first 20\% of training, then decay linearly. The 520M and 1.2B rates decay linearly from the start.

\clearpage
\paragraph{Input statistics.}
For MuonT, we sample the first 32 token positions of each sequence and every 16th position thereafter. We use a statistic momentum of 0.938 and relative damping of $10^{-3}$.

\paragraph{Baseline selection.}
For the 1.2B model at batch 4M, the lower-loss Muon run uses a learning rate of 0.016 and weight decay of 0.141421. We construct MuonT from the transferred settings, multiplying 0.022627 by $\sqrt{2}$ and keeping decay at 0.1. The 2M and 8M Muon controls use transferred settings directly. We use Marin's published JAX runs for Muon at 520M/0.5M and 1.2B/1M. At 300M/0.5M the earlier Muon control scales the embedding initialization by $1/d_{\mathrm{model}}$ instead of $1/\sqrt{d_{\mathrm{model}}}$ for model width $d_{\mathrm{model}}$.

\paragraph{Other Marin comparisons.}
At the base budgets, matched $(1/4,1/4)$ MuonT uses the hidden-matrix learning rates in Table~\ref{tab:muon-hp} except at 130M/0.5M, where it uses 0.016. For the \href{https://github.com/mohamad-amin/Toner/tree/90a2a6775c89aee0ccd71b8cc446788fab6853ac/reproduce/marin/configs/130m_overtrain}{longer runs} in Figure~\ref{fig:training-length}, we tune Muon at each budget and keep the $\sqrt{2}$ multiplier for MuonT.

\begin{table}[H]
\centering\small
\begin{tabular*}{.98\linewidth}{@{\extracolsep{\fill}}lrrrrrr@{}}
\toprule
Budget & Batch & Updates & Muon LR & MuonT LR & $\mu$ & Aux.\ $\beta_2$\\
\midrule
$2\times$ & 1.40625M & 3,640 & 0.016 & 0.022627 & 0.95 & 0.944764\\
$4\times$ & 1M & 10,240 & 0.011314 & 0.016 & 0.98 & 0.9604\\
$4\times$ & 2M & 5,120 & 0.016 & 0.022627 & 0.98 & 0.922368\\
$4\times$ & 4M & 2,560 & 0.022627 & 0.032 & 0.98 & 0.850763\\
$8\times$ & 2.8125M & 7,281 & 0.016 & 0.022627 & 0.98 & 0.892579\\
\bottomrule
\end{tabular*}
\caption{\textbf{Extended training on Marin 130M.} All runs use a decay coefficient of 0.141421 and auxiliary rate 0.006788. The $4\times$ runs at 1M and 4M compare Muon only with matched $(1/4,1/4)$ MuonT.}
\label{tab:extended-hp}
\end{table}

\begin{table}[H]
\renewcommand{\arraystretch}{1.02}
\centering\small
\begin{tabular*}{.98\linewidth}{@{\extracolsep{\fill}}llrrrrr@{}}
\toprule
Model & Batch & AdamW LR & AdamT LR & Weight decay & $\beta_2$ & Warmup steps\\
\midrule
130M & 1M & 0.008 & 0.011314 & 0.2 & 0.9604 & 707\\
130M & 2M & 0.008 & 0.011314 & 0.4 & 0.922368 & 500\\
130M & 4M & 0.011314 & 0.016 & 0.4 & 0.850763 & 354\\
300M & 1M & 0.008 & 0.011314 & 0.2 & 0.9604 & 1,414\\
300M & 2M & 0.008 & 0.011314 & 0.141421 & 0.922368 & 1,414\\
300M & 4M & 0.008 & 0.011314 & 0.282843 & 0.850763 & 707\\
520M & 2M & 0.004 & 0.005657 & 0.6 & 0.9604 & 500\\
520M & 4M & 0.004 & 0.005657 & 0.6 & 0.922368 & 354\\
\bottomrule
\end{tabular*}
\caption{\textbf{AdamW and AdamT on Marin.} Peak hidden-matrix rates and shared scalar settings. Both use $\beta_1=0.9$, linear warmup and cosine decay. AdamT retains the AdamW rate for auxiliary parameters. AdamT uses statistic momentum 0.938 and damping $10^{-3}$.}
\label{tab:adam-hp}
\end{table}

\clearpage
\subsection{Modded-nanoGPT pretraining}\label{app:nanogpt}
We train a 162M model \citep{dang2026} with 12 blocks, width 768, six 128-dimensional heads and MLP width 3,072 on 1.7B FineWeb tokens \citep{fineweb}. We evaluate on 10,485,760 held-out tokens. Our Muon and MuonT runs use Nesterov momentum 0.95 and 12 Newton--Schulz iterations. MuonT uses statistic momentum 0.95 and damping $10^{-3}$.

\begin{table}[H]
\renewcommand{\arraystretch}{1.02}
\centering\small
\begin{tabular*}{\linewidth}{@{\extracolsep{\fill}}lrrrrrrr@{}}
\toprule
 & &\multicolumn{3}{c}{Matrix LR sweep}&\multicolumn{3}{c}{MuonT in Figure~\ref{fig:fineweb}}\\
\cmidrule(lr){3-5}\cmidrule(l){6-8}
Batch & Steps & Low & Reference & High & LR & Decay & Cooldown\\
\midrule
128K & 13,000 & 0.0125 & 0.017678 & 0.025 & 0.017678 & 0.025 & 80\%\\
512K & 3,250 & 0.017678 & 0.025 & 0.035355 & 0.035355 & 0.05 & 70\%\\
1M & 1,625 & 0.017678 & 0.025 & 0.035355 & 0.035355 & 0.1 & 80\%\\
2M & 813 & 0.017678 & 0.025 & 0.035355 & 0.035355 & 0.1 & 40\%\\
\bottomrule
\end{tabular*}
\caption{\textbf{MuonT on modded-nanoGPT.} We select the rate with lowest final loss for $(1/2,1/8)$. Cooldown gives the fraction of training spent decaying the rate linearly.}
\label{tab:nano-hp}
\end{table}

Figure~\ref{fig:fineweb} uses the published Muon baseline \citep{dang2026}. Our \href{https://github.com/mohamad-amin/Toner/tree/90a2a6775c89aee0ccd71b8cc446788fab6853ac/reproduce/nanogpt}{repository} includes our local Muon and MuonT configurations and the \href{https://github.com/mohamad-amin/Toner/blob/90a2a6775c89aee0ccd71b8cc446788fab6853ac/reproduce/nanogpt/figure12_adamt_settings.json}{AdamT settings} ($\rho=0.938$). We fix decay coefficients and auxiliary rates within each batch size in the MuonT sweep.

\subsection{How FineWeb data order affects optimizer comparisons}\label{app:order}
The modded-nanoGPT loader we use reads consecutive 1,024-token sequences within each shard. Shuffling shards leaves these sequences in order, a concern also raised in \href{https://github.com/KellerJordan/modded-nanogpt/issues/174}{modded-nanoGPT issue~\#174} \citep{eify2025shuffle}. Neighboring passages from the same document can yield correlated gradients within a batch. The effects of data order may also persist across updates. If successive batches emphasize the same topic, momentum may reinforce shared gradient components, and Toner's exponential moving average of input second moments may emphasize directions common to those batches. In their account of Marin 32B, \citet{held2025shuffle} report a shift in training loss that they suspected arose from poor mixing. It disappeared after they changed both the shuffle algorithm and the data mixture.

We randomly permute sequences across 18 training shards, preserving token order within sequences. At fixed Muon settings and seed, this lowers final loss by 13--18 millinats per token (Table~\ref{tab:fineweb}). At 128K, this reduction (18.2 millinats per token) exceeds the gap between Muon and MuonT on shuffled data (5.2). We therefore compare optimizers within each data order. Since shuffling changes both batch composition and the sequence of updates, these runs cannot isolate the effect of optimizer memory.

\begin{table}[H]
\centering\small
\begin{tabular*}{.96\linewidth}{@{\extracolsep{\fill}}llrrrr@{}}
\toprule
Optimizer & Sequence order & 128K & 512K & 1M & 2M\\
\midrule
Muon & Original & 3.26929 & 3.28004 & 3.30883 & 3.36612\\
Muon & Shuffled & 3.25113 & 3.26305 & 3.29480 & 3.35291\\
MuonT & Shuffled & 3.24597 & 3.25239 & 3.27387 & 3.32122\\
\bottomrule
\end{tabular*}
\caption{\textbf{Local FineWeb validation loss (nats/token, seed 1).} MuonT uses settings selected separately on the original order. Its rates are 0.025 at 128K and 0.03536 otherwise, with decay coefficients 0.01768, 0.03536, 0.07071, and 0.07071 in batch order.}
\label{tab:fineweb}
\end{table}

\FloatBarrier

\clearpage
\section{Estimating Token Savings}\label{app:efficiency}
We estimate the number of tokens $\widehat N_{\mathrm{base}}(L_T;B)$ that Muon or AdamW would need to reach Toner's final loss $L_T$ at the same batch size $B$. We compare runs at the end of their learning-rate schedules. An intermediate checkpoint from a longer run can have a different learning rate even at the same token count \citep{wen2025wsd}.

\subsection{Fitting a loss curve at the same batch size}
\begin{figure}[H]
\centering\includegraphics[width=\paperfigwidth]{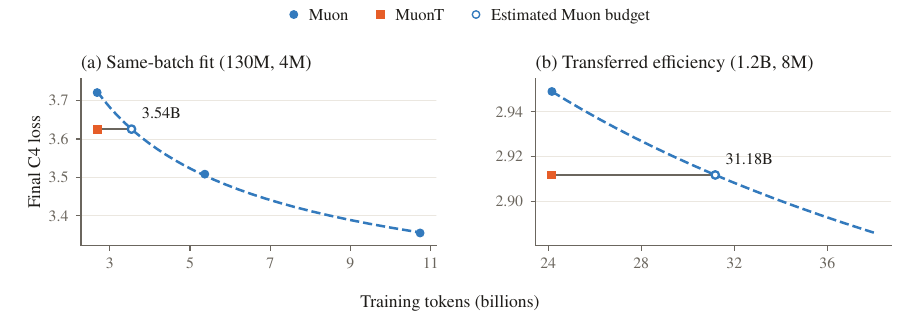}
\caption{\textbf{Estimating the Muon budget at MuonT's final loss.} Filled markers show measured endpoints. The horizontal line connects MuonT to the estimated Muon budget (open circle). The dashed curve uses (a) three Muon runs at batch 4M or (b) a single 8M run and the transfer assumption below.}
\label{fig:budgets}
\end{figure}

With several baseline budgets, we fit $L_B(N)=L_\infty+A_B N^{-p_B}$ to final losses \citep{kaplan2020,hoffmann2022}. We estimate $L_\infty$ from a reference curve and fit a line to $\log(L_B-L_\infty)$ against $\log N$. Inverting this fit gives $\widehat N_{\mathrm{base}}(L_T;B)=L_B^{-1}(L_T)$. If Toner uses $N_T$ tokens, the estimated saving is $1-N_T/\widehat N_{\mathrm{base}}(L_T;B)$. For example, on the 130M model at batch 4M, MuonT reaches a loss of 3.6258 in 2.68B tokens. Muon reaches 3.7210, 3.5085, and 3.3552 at the base, double, and quadruple budgets. The fit places Muon's matching budget at 3.54B tokens, a saving of 24.2\% (Figure~\ref{fig:budgets}a).

\subsection{Transferring estimates across training lengths}
With a single budget we cannot measure how quickly loss falls at batch $B$. We use a reference curve $L_0(N)=L_\infty+AN^{-p}$, fitted at batch $B_0$, to convert each loss $L$ to an equivalent number of tokens $N_0(L)=L_0^{-1}(L)$. From the final losses $L_B(N_1)$ and $L_{B_0}(N_1)$ measured at the base budget $N_1$, define batch efficiency as
\[
 e(B)=\frac{N_0(L_B(N_1))}{N_0(L_{B_0}(N_1))}.
\]
For example, if the two losses correspond to 8B and 10B tokens on the reference curve, then $e(B)=0.8$. We assume that a run of length $N$ at batch $B$ has the base budget's efficiency at $B(N_1/N)^g$. We use $g=0.48$ from the 130M experiments and interpolate $\log e$ against $\log B$ with a shape-preserving piecewise cubic Hermite interpolant, setting $e=1$ below $B_0$.

\clearpage
As the baseline trains longer, its batch efficiency can improve. Write $B_* = B(N_1/N_T)^g$. At a budget of $rN_T$ the effective batch becomes $B_*/r^g$, giving the equation
\begin{equation}
 r=\frac{N_0(L_T)}{N_0(L_B(N_T))}
       \frac{e(B_*)}{e(B_*/r^g)},\qquad
 \text{estimated token saving}=1-\frac{1}{r}.
 \label{eq:budget-transfer}
\end{equation}
We solve for $r$ iteratively, rounding the first ratio to four decimals, and set $\widehat N_{\mathrm{base}}(L_T;B)=rN_T$. For the 1.2B model at batch 8M, the observed losses give an estimated matching budget of 31.18B tokens (Figure~\ref{fig:budgets}b).

\begin{table}[H]
\renewcommand{\arraystretch}{1.03}
\centering\small
\begin{tabular*}{\linewidth}{@{\extracolsep{\fill}}llll@{}}
\toprule
Model & Reference batch & Same-batch fits & Efficiency transfer\\
\midrule
130M & 0.5M & 1M, 2M, 4M & $2\times$ and $8\times$ in Figure~\ref{fig:training-length}\\
300M and 520M & 0.5M & --- & 1M, 2M, 4M\\
1.2B & 1M & --- & 2M, 4M, 8M\\
\bottomrule
\end{tabular*}
\caption{\textbf{How we estimate Muon's matching budget.} At $B_0$ we use the reference curve directly. The AdamT estimates use two AdamW budgets at batch 2M.}
\label{tab:estimators}
\end{table}

\paragraph{Reference curves.}
With $N$ in billions, the 130M reference fit uses Marin's 0.5M runs at $1$--$4\times$ and its 1M run at $8\times$, giving $L_\infty=3.0483$ and $p=0.3720$. At 300M we retain $p$ and fit two budgets, giving $L_\infty=2.8771$ and $A=0.6725$. At 520M we retain $p$ and $A$ and fit $L_\infty=2.7929$ from one loss. The 520M efficiency curve uses the earlier 1M reference (3.0804), while the comparison uses the updated Muon loss (3.0765). For the 1.2B model, three 1M-batch losses at 24.16B, 48.32B, and 96.64B tokens give $L_0(N)=2.59587+0.82728N^{-0.32873}$.

\begin{table}[H]
\renewcommand{\arraystretch}{1.03}
\centering
\small
\begin{tabular}{lrrrll}
\toprule
Batch & Muon & $(1/4,1/4)$ & $(1/2,1/8)$ & Saving & Muon control \\
\midrule
1M & 2.8863 & 2.8932 & 2.8868 & $-0.6\%$ & Marin, JAX\\
2M & 2.8986 & 2.8970 & 2.8902 & $7.6\%$  & Transferred rate\\
4M & 2.9090 & 2.9024 & 2.8936 & $13.0\%$ & Best of two rates\\
8M & 2.9492 & 2.9207 & 2.9117 & $22.5\%$ & Transferred rate\\
\bottomrule
\end{tabular}
\caption{\textbf{Marin 1.2B at 24.16B tokens.} Losses are measured. Savings compare $(1/2,1/8)$ with Muon at the same batch size.}
\label{tab:large}
\end{table}

\subsection{Sensitivity to modeling assumptions}
The three 1.2B reference losses determine all three fit parameters. Both 8M losses exceed the highest loss on the 1M reference curve, so the conversion to equivalent tokens requires extrapolation. Table~\ref{tab:sensitivity} varies one assumption at a time, holding the observed losses fixed.

\begin{table}[H]
\renewcommand{\arraystretch}{1.03}
\centering\small
\begin{tabular*}{.96\linewidth}{@{\extracolsep{\fill}}lrr@{}}
\toprule
Estimation method & 130M, 4M & 1.2B, 8M\\
\midrule
Power law, $g=0.48$ where applicable & 24.2\% & 22.5\%\\
Piecewise linear in log tokens & 26.7\% & 26.4\%\\
Power law, $g=0.25$ & --- & 25.1\%\\
Power law, $g=0.75$ & --- & 20.1\%\\
\bottomrule
\end{tabular*}
\caption{\textbf{Sensitivity of MuonT savings estimates.} The log-linear alternative extends the nearest segment outside the data range. These changes do not measure seed variability.}
\label{tab:sensitivity}
\end{table}

\clearpage
\section{Additional Experimental Results}\label{app:results}
\subsection{Exponents across learning rates}\label{app:strength-details}

We selected $(1/2,1/8)$ in an initial modded-nanoGPT comparison at 128K tokens per update. With $a=1/2$ and the learning rate and scalar decay coefficient fixed, $b=1/8$ gave lower loss than $b=0$ or $1/4$. We then ran the broader sweep to see how sensitive this choice was to batch size and learning rate.

\begin{figure}[H]
\centering\includegraphics[width=\paperfigwidth]{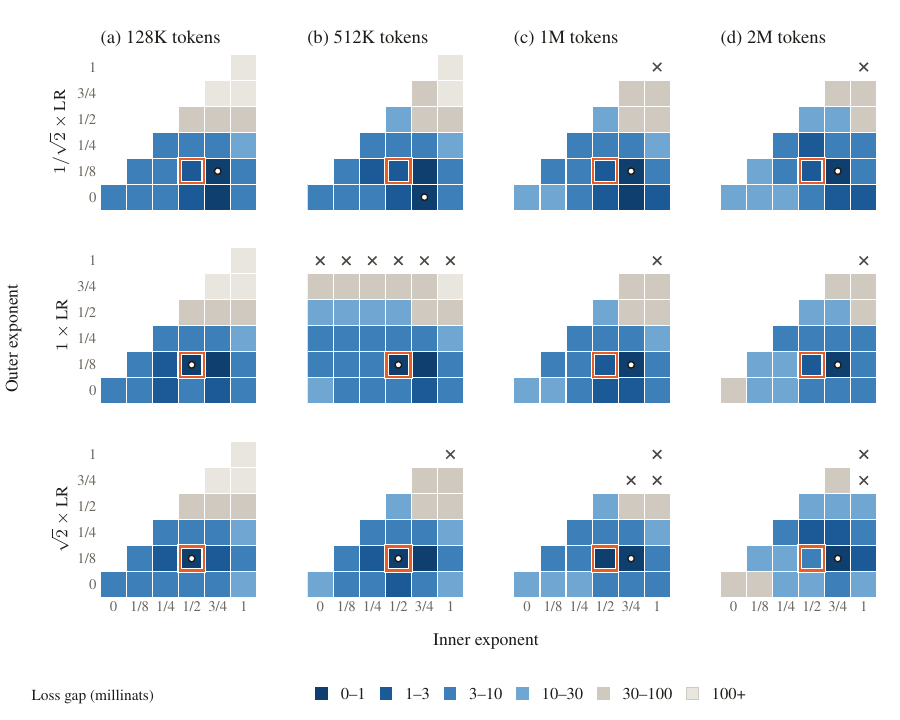}
\caption{\textbf{Sensitivity to inner and outer exponents on modded-nanoGPT.} Color shows the gap to the lowest final FineWeb loss in each grid (millinats per token), with darker blue closer to the best pair and gray 30 or more millinats away. Rows use the low, reference, and high rates in Table~\ref{tab:nano-hp}. Dots mark the best pairs and orange boxes mark $(1/2,1/8)$. Blank cells are untested and crosses mark divergence.}
\label{fig:strengths-all}
\end{figure}

Figure~\ref{fig:strengths} compares pairs at their best tested learning rates. Figure~\ref{fig:strengths-all} instead holds the learning rate fixed within each grid. We test all 36 pairs at the 512K reference rate and the 21 pairs with $b\leq a$ in each remaining grid. Of 267 runs, 251 finish and 16 diverge. We use one seed per setting and tie decay to $b$, holding the scalar coefficient fixed within each batch size (Table~\ref{tab:nano-hp}).

At 1M and 2M tokens per update, $(3/4,1/8)$ gives slightly lower loss than $(1/2,1/8)$ at all three rates. We retain $(1/2,1/8)$ across the Marin experiments and compare it with matched exponents after tuning their learning rates separately (Section~\ref{sec:analysis}).

\clearpage
\subsection{Comparison with Newton--Muon}\label{app:newton}
We compare two adaptations of Newton--Muon \citep{du2026} on modded-nanoGPT. Both implementations sample input rows and apply the regularized inverse input second moment after accumulating momentum, two differences from the published algorithm. One adaptation keeps a long averaging window, infrequent inverse updates, and blocks for the MLP contraction. The other shortens the window, updates the inverse at every step, and uses full matrices. Together these changes lower loss at every batch size (Table~\ref{tab:newton-port}).

\begin{table}[H]
\renewcommand{\arraystretch}{1.02}
\centering
\small
\begin{tabular}{lrrrr}
\toprule
 & & \multicolumn{2}{c}{Newton--Muon adaptation} & \\
\cmidrule(lr){3-4}
Batch & Muon & Long window, blocks & Short window, full & MuonT $(1/4,1/4)$\\
\midrule
512K &3.28002&3.27663&3.27349&3.27077\\
1M &3.31044&3.29561&3.29187&3.29053\\
2M &3.36889&3.34090&3.33606&3.33525\\
\bottomrule
\end{tabular}
\caption{\textbf{Final FineWeb loss at seed 0.} Both adaptations use the local Muon rate of 0.025. Matched MuonT uses its separately tuned rate. The Muon column reports our local runs.}
\label{tab:newton-port}
\end{table}

\subsection{Architecture and numerical robustness}
We compare matched $(1/4,1/4)$ MuonT with Muon within each architecture. The gains persist with GatedAttention \citep{qiu2025gated} and with the addition of GatedNorm \citep{qiu2026norm}.

\begin{table}[H]
\renewcommand{\arraystretch}{1.02}
\centering\small
\begin{tabular*}{.92\linewidth}{@{\extracolsep{\fill}}lrr@{}}
\toprule
Marin 130M architecture & 1M, $1\times$ & 2M, $4\times$\\
\midrule
Original & 17.1 & 11.4\\
GatedAttention & 11.2 & 7.2\\
GatedAttention + GatedNorm & 16.3 & 10.0\\
\bottomrule
\end{tabular*}
\caption{\textbf{Architecture checks on Marin 130M.} Positive values indicate lower loss with matched MuonT than with Muon, in millinats per token. The columns specify batch size and token budget.}
\label{tab:gated}
\end{table}

Using only the current batch to estimate $\mathbf{C}$ gives the largest loss increase in Table~\ref{tab:gated-robust}.

\begin{table}[H]
\renewcommand{\arraystretch}{1.02}
\centering\small
\begin{tabular*}{.96\linewidth}{@{\extracolsep{\fill}}llr@{}}
\toprule
Change to matched MuonT & Model & Loss reduction\\
\midrule
Fast roots in place of exact roots & Marin 130M & $0.0$\\
BF16 roots refreshed every 10 updates$^{*}$ & modded-nanoGPT & $+0.3$\\
EMA window of 4 updates instead of 16 & modded-nanoGPT & $-0.5$\\
Current batch only & modded-nanoGPT & $-4.8$\\
Damping $10^{-6}$ & Marin 130M & $-0.5$\\
Damping $10^{-2}$ & Marin 130M & $+0.1$\\
Damping $10^{-1}$ & Marin 130M & $-3.1$\\
\bottomrule
\end{tabular*}
\caption{\textbf{Numerical checks at batch 2M.} We subtract each variant's loss from the matched MuonT reference loss (millinats per token). Marin uses $2\times$ training and reference damping $10^{-3}$. $^{*}$This variant also samples locally on each device and installs factors one step later.}
\label{tab:gated-robust}
\end{table}

\clearpage
\section{Further Analysis of Input Geometry}\label{app:geometry-studies}
\subsection{The dominant direction and the mean input}
\begin{figure}[H]
\centering\includegraphics[width=\paperfigwidth]{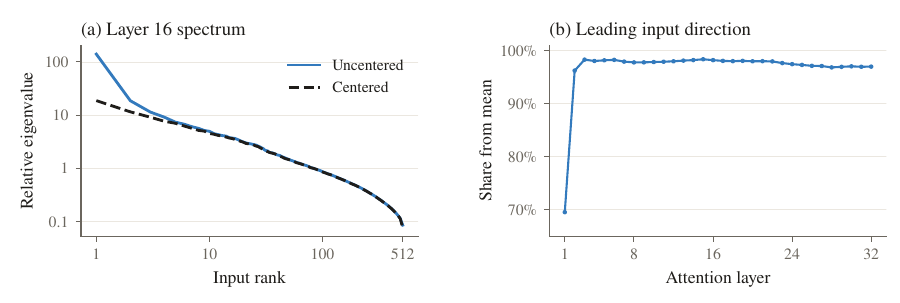}
\caption{\textbf{Mean activations in Marin 130M.} We use 16,384 token positions at the $4\times$ checkpoint. Both spectra in (a) are divided by the same $\tr(\mathbf{C})/d_{\mathrm{in}}$. Panel (b) shows $(\mathbf{q}_1^\top\bar{\mathbf{x}})^2/c_1$ for each layer.}
\label{fig:mean-input}
\end{figure}

Section~\ref{sec:geometry} does not center $\mathbf{x}$, because the mean input $\bar{\mathbf{x}}=\E[\mathbf{x}]$ also contributes to the output change. Since $\mathbf{C}=\operatorname{Cov}(\mathbf{x})+\bar{\mathbf{x}}\bar{\mathbf{x}}^\top$, the mean contributes $(\mathbf{q}_1^\top\bar{\mathbf{x}})^2$ to $c_1$. At the end of the $4\times$ Marin 130M Muon run, this contribution is 69.6\% of $c_1$ in the first layer and 96.3--98.4\% in layers 2--32 (Figure~\ref{fig:mean-input}b). In layer 16, where it is 98.2\%, centering lowers the leading eigenvalue from 140.1 to 18.8 times $\tr(\mathbf{C})/d_{\mathrm{in}}$ (Figure~\ref{fig:mean-input}a). In layers 2--32, the standard deviation of $\mathbf{q}_1^\top\mathbf{x}$ is 13--20\% of $|\mathbf{q}_1^\top\bar{\mathbf{x}}|$. This suggests that the leading direction reflects an offset shared across tokens and cannot be explained by large activations at a few sink tokens alone \citep{sun2024,qiu2026norm}. MuonT's gains also persist in architectures that target attention and residual sinks (Table~\ref{tab:gated}).

\subsection{Input energy and directional curvature}
\begin{figure}[H]
\centering\includegraphics[width=\paperfigwidth]{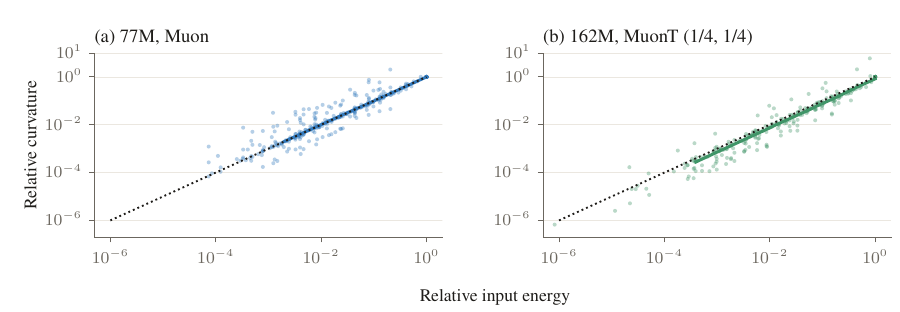}
\caption{\textbf{Directional curvature along input eigenvectors.} Each point is relative to the leading input direction of the same matrix. Solid lines give the median predictions of the per-matrix log--log fits. Dotted lines indicate proportionality. The median slopes are 0.99 across 24 matrices for Muon and 1.02 across 20 for matched $(1/4,1/4)$ MuonT.}
\label{fig:curvature}
\end{figure}

An input direction with large second moment contributes more to the output change for a given response length. We also ask how sensitive the loss is to perturbations along that direction. For each selected $\mathbf{q}_i$, we perturb the weights along $\mathbf{E}_i=\mathbf{u} \mathbf{q}_i^\top$ and compute $\langle \mathbf{E}_i,\nabla^2L[\mathbf{E}_i]\rangle$ with Hessian--vector products \citep{pearlmutter1994}, averaging over three random unit output directions $\mathbf{u}$. In a K-FAC approximation, the corresponding curvature for fixed $\mathbf{u}$ scales with $c_i$ \citep{martens2015,eschenhagen2023}. We observe a nearly proportional relationship for the measured directional curvature as well (Figure~\ref{fig:curvature}). This comparison concerns the loss Hessian along chosen directions, which need not be its eigenvectors. The Fisher approximation and the exact Hessian can differ \citep{kunstner2019}.

\clearpage
\section{Learning Curves}\label{app:additional-histories}
We show 77 Marin runs. The upper plots span the full training budget and omit early losses above 6 nats per token. The lower plots expand the shaded second half of training.

\begin{figure}[H]
\centering\includegraphics[width=\paperfigwidth]{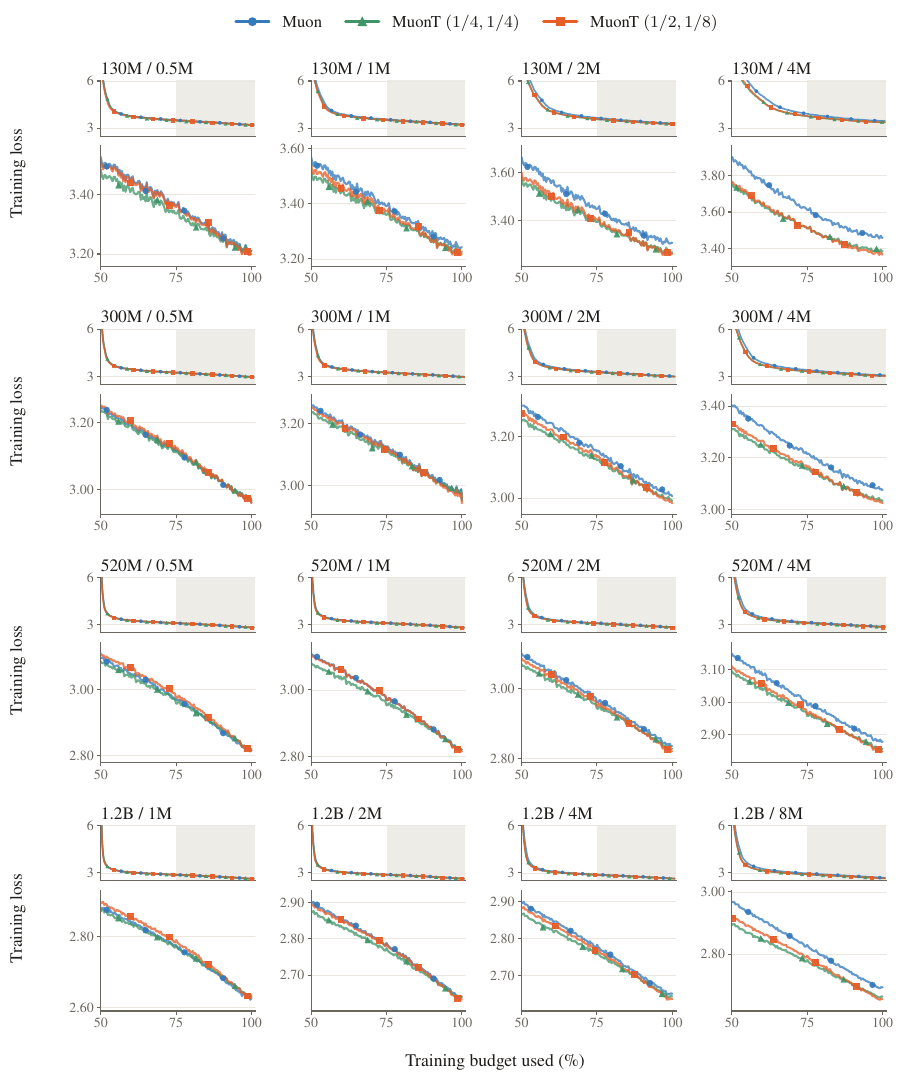}
\caption{\textbf{Training loss at the base budgets.} Lines show window averages. We expand the shaded interval below on a separate linear scale. Titles give model and batch size.}
\label{fig:hist-muon-train}
\end{figure}
\clearpage
\begin{figure}[H]
\centering\includegraphics[width=\paperfigwidth]{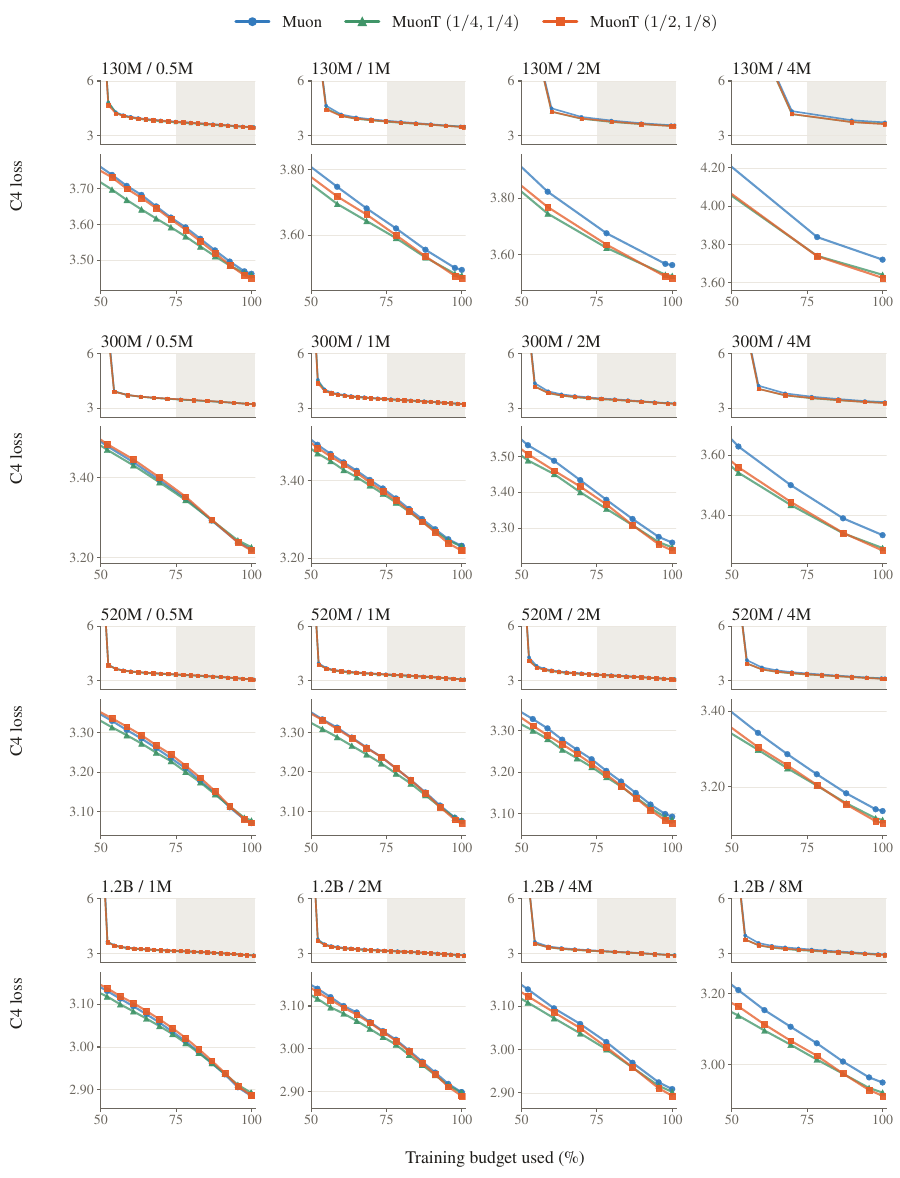}
\caption{\textbf{C4 validation loss for the 48 runs in Figure~\ref{fig:hist-muon-train}.} Below each full run we expand the second half of training. Markers indicate evaluations. The Muon curves for 520M at 0.5M and 1.2B at 1M use Marin's published histories.}
\label{fig:hist-muon-val}
\end{figure}
\clearpage
\clearpage
\begin{figure}[H]
\centering\includegraphics[width=\paperfigwidth]{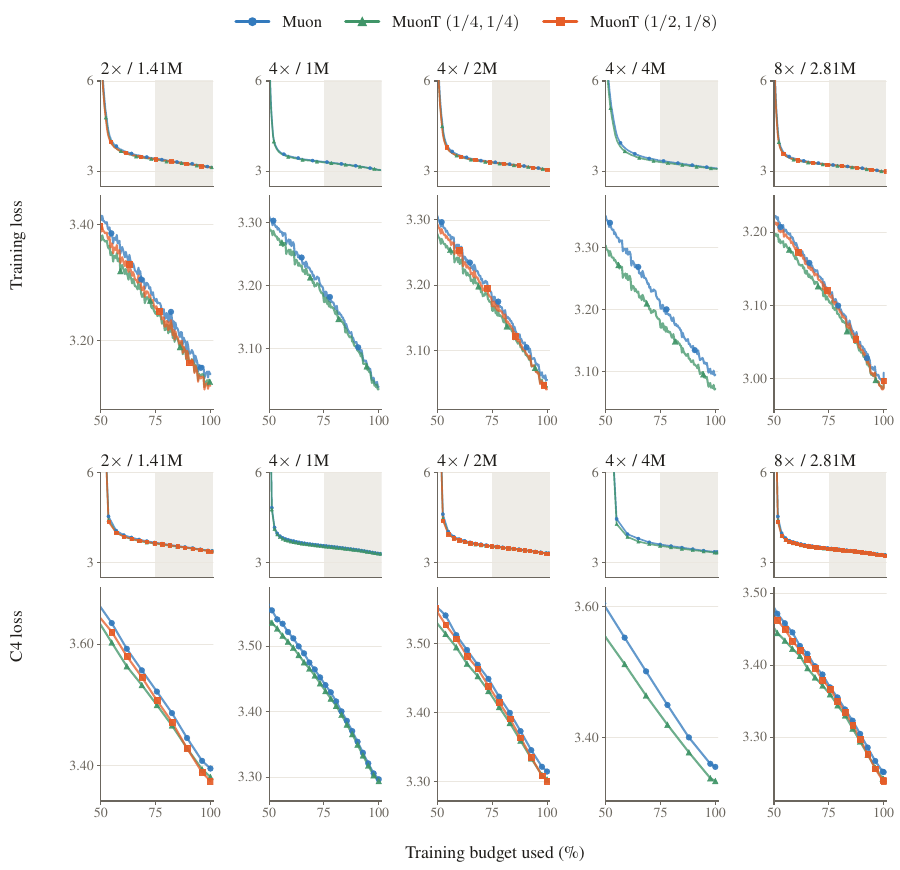}
\caption{\textbf{Longer training on Marin 130M.} The $2\times$, $4\times$, and $8\times$ runs in Figure~\ref{fig:training-length} use batches of 1.40625M, 2M, and 2.8125M tokens per update. The additional $4\times$ comparisons at 1M and 4M include only Muon and matched $(1/4,1/4)$ MuonT.}
\label{fig:hist-long}
\end{figure}

\end{document}